\documentclass[journal]{IEEEtran}
\usepackage[utf8]{inputenc}
\usepackage[T1]{fontenc}
\usepackage{mathptmx}
\usepackage{amssymb}
\usepackage{textcomp}
\usepackage{newunicodechar}
\newunicodechar{±}{\ensuremath{\pm}}
\newunicodechar{·}{\ensuremath{\cdot}}
\newunicodechar{½}{\textonehalf{}}
\newunicodechar{×}{\ensuremath{\times}}
\newunicodechar{Δ}{\ensuremath{\Delta}}
\newunicodechar{Σ}{\ensuremath{\Sigma}}
\newunicodechar{Φ}{\ensuremath{\Phi}}
\newunicodechar{Ψ}{\ensuremath{\Psi}}
\newunicodechar{α}{\ensuremath{\alpha}}
\newunicodechar{β}{\ensuremath{\beta}}
\newunicodechar{γ}{\ensuremath{\gamma}}
\newunicodechar{δ}{\ensuremath{\delta}}
\newunicodechar{θ}{\ensuremath{\theta}}
\newunicodechar{ι}{\ensuremath{\iota}}
\newunicodechar{κ}{\ensuremath{\kappa}}
\newunicodechar{λ}{\ensuremath{\lambda}}
\newunicodechar{μ}{\ensuremath{\mu}}
\newunicodechar{ρ}{\ensuremath{\rho}}
\newunicodechar{σ}{\ensuremath{\sigma}}
\newunicodechar{τ}{\ensuremath{\tau}}
\newunicodechar{φ}{\ensuremath{\varphi}}
\newunicodechar{χ}{\ensuremath{\chi}}
\newunicodechar{‖}{\ensuremath{\|}}
\newunicodechar{†}{\dag{}}
\newunicodechar{…}{\ldots{}}
\newunicodechar{′}{\ensuremath{{}^{\prime}}}
\newunicodechar{←}{\ensuremath{\leftarrow}}
\newunicodechar{→}{\ensuremath{\rightarrow}}
\newunicodechar{⇒}{\ensuremath{\Rightarrow}}
\newunicodechar{∂}{\ensuremath{\partial}}
\newunicodechar{∈}{\ensuremath{\in}}
\newunicodechar{−}{\ensuremath{-}}
\newunicodechar{∗}{*}
\newunicodechar{√}{\ensuremath{\surd}}
\newunicodechar{∝}{\ensuremath{\propto}}
\newunicodechar{∞}{\ensuremath{\infty}}
\newunicodechar{≈}{\ensuremath{\approx}}
\newunicodechar{≡}{\ensuremath{\equiv}}
\newunicodechar{≤}{\ensuremath{\leq}}
\newunicodechar{≥}{\ensuremath{\geq}}
\newunicodechar{≫}{\ensuremath{\gg}}
\newunicodechar{≳}{\ensuremath{\gtrsim}}
\newunicodechar{⊥}{\ensuremath{\perp}}
\newunicodechar{⌈}{\ensuremath{\lceil}}
\newunicodechar{⌉}{\ensuremath{\rceil}}
\newunicodechar{⌊}{\ensuremath{\lfloor}}
\newunicodechar{⌋}{\ensuremath{\rfloor}}
\newunicodechar{□}{\ensuremath{\square}}
\usepackage{graphicx}
\usepackage{adjustbox}
\usepackage{url}
\usepackage[hidelinks]{hyperref}
\begin{document}
\title{ELOCK: Elite Locking in Maximum-Likelihood Gaussian Estimation-of-Distribution Algorithms}
\author{Jun~Zhang,~\IEEEmembership{Fellow,~IEEE}, Tong~Qian, and Weijie~Yu%
\thanks{This work was supported in part by the National Research Foundation of Korea under Grants RS-2025-00555463 and RS-2025-25456394. (Corresponding author: Jun Zhang.)}%
\thanks{Jun Zhang is with Hanyang University ERICA, South Korea; Nankai University, China; and Chaoyang University of Technology, Taiwan (e-mail: junzhang@ieee.org).}%
\thanks{Tong Qian is with Nankai University, Tianjin, China (e-mail: qiantongnku@163.com).}%
\thanks{Weijie Yu is with Sun Yat-sen University, Guangzhou, China (e-mail: yuweijie6@mail.sysu.edu.cn).}}
\markboth{Preprint}{ELOCK: Elite Locking in Maximum-Likelihood Gaussian Estimation-of-Distribution Algorithms}
\maketitle
\begin{abstract}
Gaussian estimation-of-distribution algorithms (EDAs) that combine elitism, maximum-likelihood (ML) estimation and adaptive variance scaling can stall on long slopes. Classical variance-collapse analyses contain no elite and do not explain this stall. We identify the stall as a distinct state, elite locking (ELOCK), and derive a quantitative theory of it. It has three parts: a gap map, a locking criterion and sampling probes. The gap map follows the standardised gap between the elite and the mean under a deterministic moment closure: the elite enters the ML estimate, the distribution contracts towards it, and the improvement-triggered scaling rule rarely fires. The criterion, in closed form, decides whether a locked fixed point exists; its gap and contraction rate follow from the truncated population size and the mean and variance of the selected tail, without fitted parameters. The probes, skewed and heavy-tailed sampling factors that preserve the Gaussian mean and covariance, enter the theory through two numbers each. They explain why variance scaling does not cure the stall and indicate two repairs: a scale controlled by cumulative step-size adaptation with adequate damping, or the anticipated mean shift, which adds motion without waiting for an improvement. In 40 cells with predictions fixed in advance (20–50 dimensions), the measured locked gap is within −6.3\% to +3.4\% of the predicted one, and both repairs raise the success of the locking factors on the tested far-start quadratic functions from at most 2 to 30 of 30 runs.
\end{abstract}
\begin{IEEEkeywords}
estimation of distribution algorithms, elite locking, premature convergence, elitism, maximum-likelihood estimation, adaptive variance scaling, anticipated mean shift, skewed sampling, CMA-ES.
\end{IEEEkeywords}

\section*{1. Introduction}

Continuous estimation-of-distribution algorithms (EDAs) of the EMNA (estimation of multivariate normal algorithm) family [1] estimate a multivariate normal distribution from the selected part of the population and sample the next generation from it. On a slope — far from the optimum, where the objective is locally almost linear — ML estimation from a truncated sample shrinks the variance along the gradient by a fixed factor every generation (for Gaussian sampling and truncation ratio τ = 0.35 the retained-variance ratio is r = 1 + cφ(c)/τ − (φ(c)/τ)\textsuperscript{2} = 0.288 with c = Φ\textsuperscript{\ensuremath{-}1}(1 − τ)), so that the total displacement is a geometric series and the algorithm stalls. This \emph{variance collapse} was analysed for UMDA\textsubscript{c} (the continuous univariate marginal distribution algorithm) and EMNA on linear and monotone functions [2], [3], [4], and a family of remedies followed: adaptive variance scaling (AVS) triggered by improvements [5], its standard-deviation-ratio trigger (SDR-AVS) [6], and the anticipated mean shift (AMS) of AMaLGaM [7], [8]; Pošík [9] showed that a global step-size rule alone prevents premature convergence of a simple EDA. Elitism — carrying the best-so-far point into the next population — is added almost universally.

This paper is about what happens when the three standard ingredients — ML estimation, an improvement-triggered scaling rule and elitism — are combined, as they are in many practical EDAs. We show that the resulting stall on long slopes is not the classical variance collapse of a free population, and that AVS cannot cure it, because the elite enters the ML estimate as one of the M selected points: mean and covariance become anchored to the elite, the population contracts towards it at a rate set by the elite's standardised gap g, the gap converges to a stable fixed point g\textsubscript{s} at which a sample overtakes the elite only with a small probability per generation — and an overtaking sample becomes the new anchor at almost the same gap, so the state re-forms — and therefore the scaling rule fires rarely and briefly. We call this \textbf{elite locking} (ELOCK). It is a fixed point of a map we can write down, it is quantitatively predictable, and it is metastable rather than absorbing (Section 3.4). (“Closed form” below refers to the existence criterion (4); the locked gap g\textsubscript{s} itself is the root of a scalar equation. “Parameter-free” means that no quantity is fitted to the locked gaps: the prediction uses only M and the two channel quantities of the factor.)

The analysis grew out of an attempt to improve the far-from-optimum behaviour of a maturity-gated skewed EDA [21]. Replacing the Gaussian along the direction of motion by a \emph{moment-preserving} skewed factor — same mean and covariance, non-zero third cumulant — lets some factors escape the plateau and not others, and the factor family (half-normal, Gamma(k), Laplace, Student-t, triangular, Johnson SU, …) turned out to be an ideal set of exchangeable probes: each factor enters the locking theory only through two numbers, the mean Δ\textsubscript{w} and variance r\textsubscript{w} of its selected upper tail.

\textbf{Contributions}, grouped by evidential status (every confirmatory claim below was written down with its decision rule before the corresponding runs; “pre-registered” and “registered” in this paper refer to this internal record of the authors, not to a deposit with a third-party registry. The registration files, programs, raw per-generation data and re-computations are kept by the authors and are not yet publicly available — Supplementary Material S1, S2).

\emph{Theorem} (Section 3). A closed-form one-dimensional map for the elite gap, obtained by a deterministic moment closure; the existence criterion for its positive fixed points (the locked state of the closure); the locked gap g\textsubscript{s}, the contraction rate a(g\textsubscript{s} − Δ\textsubscript{w})/g\textsubscript{s} ≈ 1 − Δ\textsubscript{w}/g\textsubscript{s} and the elite's share of the along-slope variance; together with the moment-preserving skewed sampling family that supplies the probes (Section 2).

\emph{Pre-registered confirmatory results.} (i) g\textsubscript{s} predicted without fitted parameters in 40 registered cells across dimensions, truncation ratios, population sizes, two landscapes and two random streams, plus two later cells of a new factor; a √M null model has twice the error (Section 4). (ii) Locking strengthens with τ and with D; along N the registered prediction reversed for the intermediate factors; a failure mode at M/D ≈ 2.9 consistent with covariance-estimation degeneration and its empirical boundary located (Section 6). (iii) At matched r\textsubscript{w}, and at matched r\textsubscript{w} and kurtosis, right-skewed factors leave the plateau more often (Section 6.3). (iv) Eight interventions on two algorithm families — in the covariance matrix adaptation evolution strategy (CMA-ES), elite injection with step-size adaptation on, step-size adaptation off, and both; in the EDA, a CSA-controlled scale, an isotropic covariance, the elite excluded from the estimate, SDR-AVS in place of AVS, and the anticipated mean shift — all eight are consistent with the theorem's premises, one of them (elite injection into CMA-ES with step-size adaptation off) after a correction: registered and first reported as “fatal”, it turned out on re-examination with the stopping rules disabled to be a long plateau followed by convergence — the tested CMA-ES has no ML re-estimate, the third ingredient of the lock (Section 7.1). (v) A pre-registered benchmark check of the resulting design rule on ten functions refuted its registered form; after the external review described in Section 7.1 it separates into: a CSA-controlled scale with adequate damping and AMS both convert the far-start Sphere and Ellipsoid from 0–2/30 to 30/30 for the locking factors, and only AMS does so on the far-start Rosenbrock (Section 7.5). (vi) The Monte-Carlo error of the channel quantities propagates to ≤ 1 \% of g\textsubscript{s} at M = 178 (Section 4). (vii) The expansion rate after ignition is ordered across factors exactly as the empirical index M\textsubscript{w} = r\textsubscript{w} + Δ\textsubscript{w}\textsuperscript{2} (Section 5).

\emph{Exploratory results.} The two-step escape mechanism through the curvature channel; the numerically triggered re-inflation of collapsed populations as an unplanned perturbation experiment; the reversal of the registered N-prediction; the reasons two reduced models fail (Section 5, Appendix A).

What this paper does \textbf{not} claim: that the criterion is a necessary or a sufficient condition for stagnation of the full algorithm, or that its sign predicts success (neither holds, Section 3.4); that skewness per se is the mechanism variable (the channel quantities are); that within a factor the runs that escape expand faster than those that do not (the data do not show it); that the maturity statistic of the gated sampler “detects stagnation” (Section 8); and anything about multimodal or curved-valley landscapes (Section 9).

\subsection*{1.1 Related work}

Variance collapse of ML Gaussian EDAs under truncation selection was derived for UMDA\textsubscript{c} with tournament and truncation selection on linear and quadratic functions [2], [3] and documented for EMNA-type algorithms with the recommendation to maintain diversity [4]; these analyses contain no elite and predict geometric contraction with the retained-variance ratio r. Adaptive variance scaling [5] multiplies the covariance by a factor that grows while improvements are found and shrinks otherwise; the correlation trigger of [5] was replaced by the standard-deviation ratio in [6], which fires only when improvements lie far from the mean. AMaLGaM [7], [8] adds the anticipated mean shift — a displacement of part of the new sample along the recent mean movement — and this, Section 7.3 indicates for our reference EDA, is the component that defeats elite locking — SDR-AVS alone does not there — the reason being the elite anchor rather than variance collapse; this is where the present analysis adds to [7]. Očenášek et al. [10] added variance adaptation to a mixed Bayesian EDA. CMA-ES [11], [12] controls scale by cumulative step-size adaptation (CSA) and never re-inserts the best-so-far point into its estimate, which places it outside the theorem's premises; Section 7.1 tests what happens when an anchor is injected. Pošík [9] showed that a global step-size rule prevents premature convergence of a non-elitist EDA; Section 7.2 shows that the same holds \emph{with} the elite in the estimate, because the step-size rule removes the second premise of the theorem. Progress-rate theory for truncation selection [13] supplies the retained-variance and selection-differential formulas we use for the Gaussian factor at the default setting; for the other settings and for non-Gaussian factors we estimate them by Monte Carlo. Non-Gaussian sampling itself has a longer history. Heavy-tailed mutations — Cauchy in fast evolutionary programming [14] and Lévy-stable in [15] — were introduced to lengthen the occasional step; the same motivation carried into EDAs as a Gaussian–Lévy mixture in a univariate EDA for large-scale problems [16] and as a Student's-t replacement for the Gaussian model [17]. These distributions are symmetric: they change the kurtosis of the sampling distribution, not its skew. Skewed sampling appears in evolution strategies as \emph{directed mutation} [18]–[20], where an asymmetric mutation distribution with a self-adapted asymmetry parameter biases offspring in a preferred direction; the step-size-preserving operator of [19] and the skew-normal operator of [20] are the closest precursors of the moment-preserving family of Section 2.2, which fixes the first two moments while varying the shape. Retaining the best solution in an ML Gaussian EDA is itself standard — AMaLGaM maintains one elitist solution [8] — and skewed sampling inside an ML Gaussian EDA is the subject of our earlier preprint [21]. What this paper adds is narrower: a standardised-gap closure for a single best-so-far point that re-enters the ML estimate, the existence criterion for its positive fixed points, and a quantitative test of the predicted gap. We are not aware of an earlier closed-form prediction of this locked state.

\section*{2. Preliminaries}

\subsection*{2.1 The algorithm family}

We study an elitist ML Gaussian EDA with adaptive variance scaling and a maturity-gated skewed sampler (our reference implementation; its skew-normal member — the half-normal factor of Section 2.2 — and the maturity gate are described in our earlier preprint [21], the gated form in its supplementary material), which with the gate closed is exactly EMNA + AVS + elitism. One generation (population N, truncation ratio τ, M = ⌊τN⌋):

Generation t holds a population X\textsubscript{t} of N points with values f(X\textsubscript{t}) and the best-so-far point x\textsubscript{e} with value f\textsubscript{e} (initially the best of X\textsubscript{0}); the AVS multiplier starts at mult\textsubscript{0} = 1.

\begin{enumerate}
\item Select the M best of X\textsubscript{t}. With elitism on, x\textsubscript{e} is one of the N points (it was written into slot 0 of X\textsubscript{t} before evaluation and is re-evaluated with the others, so every generation costs N evaluations), hence it is always among the selected.
\item μ\textsubscript{t} ← mean of the selected set; C\textsubscript{t} ← their ML covariance (divisor M) plus 10\textsuperscript{\ensuremath{-}14}·tr(C\textsubscript{t})/D·I; L\textsubscript{t} ← chol(C\textsubscript{t}). (The ridge is the only numerical safeguard; it matters only after the collapse of Section 5.1.)
\item Maturity gate: with the one-generation shift δ\textsubscript{t} = μ\textsubscript{t} − μ\textsubscript{t−1} whitened by L\textsubscript{t}, the path is p\textsubscript{t} = (1 − c\textsubscript{p}) p\textsubscript{t−1} + √(c\textsubscript{p}(2 − c\textsubscript{p})) √M L\textsubscript{t}\textsuperscript{\ensuremath{-}1}δ\textsubscript{t} (p\textsubscript{0} = 0, c\textsubscript{p} = 0.3); m\textsubscript{t} = (M − D − 2)/M · ‖p\textsubscript{t}‖\textsuperscript{2}/D, whose expectation under neutral selection is 1 for the Gaussian in the ideal Wishart model ((M − D − 2)/M is the usual correction for the inverse of a Wishart estimate) and within about 2 \% of 1 for the Gaussian, half-normal and exponential factors in simulations of the implemented statistic (Supplementary Material S3); ι = clip((m − θ\textsubscript{1})/(θ\textsubscript{2} − θ\textsubscript{1}), 0, 1), (θ\textsubscript{1}, θ\textsubscript{2}) = (2, 6); the skew vector is d = ι ρ\textsubscript{max} û along the whitened direction û of the averaged shift, ρ\textsubscript{max} = 0.95.
\item Sample N new points x = μ\textsubscript{t} + √mult\textsubscript{t} · L\textsubscript{t} y with y from the family of Section 2.2 (direction \^{d}, strength s = ‖d‖ = ι ρ\textsubscript{max}); write x\textsubscript{e} into slot 0.
\item Evaluate; x\textsubscript{e} ← best of the N (unchanged if no sample beats it); AVS: mult\textsubscript{t+1} ← min(mult\textsubscript{t}/0.9, 10) if x\textsubscript{e} improved, else max(0.9·mult\textsubscript{t}, 1).
\end{enumerate}

All diagnostics of this paper are recorded at step 5 of generation t: the gap g\textsubscript{t} = (x\textsubscript{e} − μ\textsubscript{t})·u/σ\textsubscript{u} with μ\textsubscript{t}, C\textsubscript{t} the estimate that generated the sample and x\textsubscript{e} the elite \emph{after} the evaluation. While the elite is not overtaken it belongs to the selected set behind (μ\textsubscript{t}, C\textsubscript{t}) and |g\textsubscript{t}| ≤ √(M − 1) = 13.3 (Cauchy–Schwarz, M = 178); when a new sample becomes the elite, g\textsubscript{t} measures that sample's position in the old sampling coordinates and is not bounded (Section 7.3). Every variant below runs this loop with one switch changed.

With ι ≡ 0 the sampler is Gaussian; the Gaussian baseline below is this variant, and the factor is otherwise exchanged in step 4 only. Unless a setting says otherwise, τ = 0.35; N = 111, 285, 509, 1077 for D = 10, 20, 30, 50 (M = 38, 99, 178, 376; the population-size rule of our reference implementation); T = 800 generations; initial population N(0, I) with the optimum at 30·1 (initial distance 30√D ≈ 164 in D = 30); 30 independent runs per cell. We say a run is \emph{locked} if mult ≡ 1 over generations 60–150 (the registered definition; Section 3 shows that such runs sit on a gap plateau, and Section 3.4 that a plateau can also contain isolated overtaking events), that it \emph{leaves the plateau} if its best value is below 1 at generation 800, and that it \emph{converges} if it reaches 10\textsuperscript{\ensuremath{-}8} within 800 generations. Because T = 800 mixes “still locked” with “escaped but slow” in the convergence count, all ordering statements use the plateau-leaving count.

\subsection*{2.2 The moment-preserving skewed family}

In whitened coordinates, y = s·w·u + Q z, with u a unit direction, w a standardised one-dimensional factor, z \textasciitilde{} N(0, I\textsubscript{D}) independent of w, Q = I − β u u\textsuperscript{T}, (1 − β)\textsuperscript{2} = 1 − s\textsuperscript{2}, s ∈ [0, 1). (In Sections 2.2 and 2.3 u is the skew direction in whitened coordinates — û of Section 2.1 in the algorithm. In the gap diagnostic of Section 2.1 and from Section 3 on, u denotes the physical unit direction towards the optimum; its image in whitened coordinates is v = L\textsuperscript{T}u/‖L\textsuperscript{T}u‖, with ‖L\textsuperscript{T}u‖ = σ\textsubscript{u}.)

\textbf{Proposition 1 (moment preservation and cumulants).} For any w with finite variance, E y = 0 and Cov y = I. If E|w|\textsuperscript{n} < ∞, the marginal along u, y\textsubscript{u} = s w + √(1 − s\textsuperscript{2}) z\textsubscript{u}, has cumulants κ\textsubscript{n}(y\textsubscript{u}) = s\textsuperscript{n} κ\textsubscript{n}(w), n ≥ 3; in particular skewness s\textsuperscript{3}γ\textsubscript{w}. Components orthogonal to u are i.i.d. standard normal. \emph{Proof.} Cov y = s\textsuperscript{2} u u\textsuperscript{T} + Q Q\textsuperscript{T} and Q Q\textsuperscript{T} = I − (2β − β\textsuperscript{2}) u u\textsuperscript{T} with 2β − β\textsuperscript{2} = s\textsuperscript{2}; cumulants of independent summands add and those of a normal vanish beyond order two. □

\textbf{Proposition 2 (skewness in an arbitrary direction).} If e makes angle θ with u, the skewness of e\textsuperscript{T}y is s\textsuperscript{3}γ\textsubscript{w} cos\textsuperscript{3}θ. □

\textbf{Proposition 3 (neutral selection).} Conditional on the history, let the weights be fixed, or random but independent of the current fresh samples; the re-inserted elite, a fixed non-zero point given the history, is not one of these samples. Then any weighted sum of the fresh samples has conditional mean 0 and conditional covariance (Σw\textsubscript{i}\textsuperscript{2}) I, exactly as in the Gaussian case; hence the expectation of the rank-μ covariance estimate and of a path accumulated with a \emph{fixed} whitening matrix do not depend on the factor. □ The maturity statistic m of Section 2.1 and ‖p\textsubscript{σ}‖\textsuperscript{2} in CMA-ES are self-normalised (the whitening uses the covariance estimated from the same samples), so the proposition does not cover them. For m, the Gaussian/Wishart correction supplies the null target E m = 1, and the evidence for the implemented statistic is a simulation under neutral selection (M of the N fresh samples selected at random, no elite; D = 30, M = 178, s = 0.95), which gives E m within about 2 \% of 1 for the Gaussian, half-normal and exponential factors (0.995, 1.011 and 1.009 in the original calibration of 40 runs; 1.000, 0.990 and 0.982, each ± 0.001, in a re-computation with 8000 runs and the gate forced open; Supplementary Material S3). Neither the proposition nor the simulation says anything about these statistics under actual (non-neutral) selection.

\textbf{Proposition 4.} For f(x) = ½(x − x*)\textsuperscript{T}H(x − x*), E f(μ + σAy) = f(μ) + ½σ\textsuperscript{2} tr(A\textsuperscript{T}HA) for any y with mean 0 and covariance I. □

(A second-order Cornish–Fisher formula for the one-generation progress on a linear function is given in Appendix A; its truncation is not asymptotically consistent and it is used only as a numerical observation.)

\subsection*{2.3 Channel quantities}

For a factor w and truncation ratio τ, draw N standardised values of the along-u marginal at s = 0.95 (the strength the gate keeps during locking, Section 3.5), keep the largest M = τN, and call \textbf{Δ\textsubscript{w}} and \textbf{r\textsubscript{w}} the mean and variance of the kept values in units of the sampling standard deviation. For the Gaussian at the default setting (τ = 0.35, D = 30) we use the population moments of the truncated normal, Δ\textsubscript{w} = φ(c)/τ = 1.058 and r\textsubscript{w} = 0.288 (the N → ∞ limit); for the other factors, and for every factor including the Gaussian at the other settings of Section 4, they are finite-N Monte-Carlo estimates at that setting's own (τ, N) (3000–4000 replicates), as registered. The two conventions have slightly different targets; for the Gaussian both are tabulated for all eight settings in Supplementary Material S3 (the predicted g\textsubscript{s} differs by at most 0.5 \% for M ≥ 88 and by 2.1 \% at M = 38). Table 1 lists the probes. Δ\textsubscript{w} varies by less than 15 \% across factors; r\textsubscript{w} varies three-fold. The locking theory depends on the factor \emph{only} through (Δ\textsubscript{w}, r\textsubscript{w}). Two approximations are made here and quantified later: the quantities are those of the M largest of N draws, whereas in the locked state the M − 1 non-elite selected points are the M − 1 largest of N − 1 draws conditioned on not exceeding the elite (a finite-M difference for which we give no bound); and s = 0.95 is the strength applied along the whitened path direction û, whereas selection acts along v, the image of the slope direction u in whitened coordinates — in locked runs the two are aligned with cos θ = û\textsuperscript{T}v ≈ 0.93–0.94 (Section 4, remark on alignment).

\begin{table*}[!t]\centering
{\footnotesize \textbf{Table 1. Probe factors at τ = 0.35, D = 30 (M = 178).} Each factor w is the named distribution (SciPy parameterisation: laplace, t(df = 5), gamma(a = k), johnsonsu(a = −0.2, b = 1.6), triang(c = 0), halfnorm, expon) standardised to mean 0 and variance 1; the along-u marginal of the sample is y\textsubscript{u} = s w + √(1 − s\textsuperscript{2}) z with s = 0.95, whose skewness and excess kurtosis are s\textsuperscript{3}γ\textsubscript{w} and s\textsuperscript{4}κ\textsubscript{4}. γ\textsubscript{w} and κ\textsubscript{4}: skewness and excess kurtosis of w; F\textsubscript{max}, g\textsubscript{s} from (4). Channel quantities by finite-N Monte Carlo (4000 replicates; Johnson SU 3000) except the Gaussian, for which this table uses the population closed form; for the other settings of Section 4 the quantities of every factor, the Gaussian included, are the finite-N Monte-Carlo estimates at that setting's (τ, N) (3000 replicates, the registered grid), which is why, e.g., the Gaussian at D = 10 has F\textsubscript{max} = +0.14 and g\textsubscript{s} = 4.25 where the population moments give +0.12 and 4.16 (Supplementary Material S3 tabulates both). For the non-Gaussian factors the g\textsubscript{s} column is from the D = 30 channel-quantity estimate of the settings grid of Section 4 (the grid behind Table 2); the Monte-Carlo stream of the threshold study differs in the last digit for three factors (Gamma(64) 9.97, Gamma(16) 9.10, triangular 9.91). The further factors of Sections 3.6, 5 and 8 and Appendix A — Beta(1,3), Beta(2,5), Weibull(2), Weibull(1.5) and Gamma(0.5) — are SciPy's beta(a, b), weibull\textsubscript{min}(c) and gamma(a), standardised in the same way.\par}\vspace{4pt}
\begin{adjustbox}{max width=\textwidth}
\begin{tabular}{lccccccc}\hline
Factor w & γ\textsubscript{w} & κ\textsubscript{4} & Δ\textsubscript{w} & r\textsubscript{w} & M\textsubscript{w} = r\textsubscript{w} + Δ\textsubscript{w}\textsuperscript{2} & F\textsubscript{max} & g\textsubscript{s} \\\hline
Gaussian & 0 & 0 & 1.058 & 0.288 & 1.407 & +1.56 & 10.67 \\
Laplace & 0 & 3 & 0.979 & 0.453 & 1.411 & +0.49 & 8.63 \\
Student t(5) & 0 & 6 & 0.995 & 0.418 & 1.408 & +0.68 & 9.13 \\
Gamma(64) & 0.25 & 0.09 & 1.070 & 0.347 & 1.493 & +1.07 & 9.98 \\
Gamma(16) & 0.50 & 0.38 & 1.079 & 0.411 & 1.575 & +0.63 & 9.09 \\
Gamma(10) & 0.63 & 0.60 & 1.082 & 0.451 & 1.622 & +0.40 & 8.45 \\
Johnson SU(−0.2, 1.6) & 0.35 & 3.25 & 1.008 & 0.473 & 1.489 & +0.36 & 8.22 \\
Triangular(0) & 0.57 & −0.60 & 1.137 & 0.347 & 1.640 & +1.01 & 9.92 \\
Half-normal & 0.995 & 0.87 & 1.109 & 0.533 & 1.763 & −0.03 & none \\
Exponential & 2.0 & 6 & 1.048 & 0.897 & 1.994 & −0.97 & none \\
\hline\end{tabular}
\end{adjustbox}
\end{table*}

\section*{3. The elite-locking theorem}

\subsection*{3.1 Setting}

Far-from-optimum Sphere f(x) = |x − x*|\textsuperscript{2}, mean μ at distance R ≫ population scale, u = (x* − μ)/R. For a displacement y with along-u component y\textsubscript{u} and orthogonal part y\textsubscript{⊥},

\begin{center}\begin{tabular*}{\columnwidth}{@{\extracolsep{\fill}}c@{}r@{}}f(μ + y) − R\textsuperscript{2} = −2R y\textsubscript{u} + y\textsubscript{u}\textsuperscript{2} + |y\textsubscript{⊥}|\textsuperscript{2}. & (1)\end{tabular*}\end{center}

For large R selection is dominated by the linear term; the quadratic \emph{curvature term} |y\textsubscript{⊥}|\textsuperscript{2} is secondary. Let σ\textsubscript{u}\textsuperscript{2} = u\textsuperscript{T}Cu, σ\textsubscript{⊥}\textsuperscript{2} = (tr C − σ\textsubscript{u}\textsuperscript{2})/(D − 1), and define the selection-pressure ratio q = 2Rσ\textsubscript{u}/(√(2(D − 1)) σ\textsubscript{⊥}\textsuperscript{2}). The elite's displacement from the mean is e, with e\textsubscript{u} = e·u, standardised \textbf{gap} g = e\textsubscript{u}/σ\textsubscript{u} and relative orthogonal offset ρ\textsubscript{e} = |e\textsubscript{⊥}|\textsuperscript{2}/((D − 1)σ\textsubscript{⊥}\textsuperscript{2}).

\subsection*{3.2 The one-dimensional elite-gap model}

Keep only the along-u position. One generation: draw N samples y\textsubscript{i} = √mult·σ\textsubscript{u}·x\textsubscript{i} with x\textsubscript{i} standardised factor values; replace sample 0 by the elite y\textsubscript{0} = e\textsubscript{u}; keep the M largest; μ ← μ + mean(selected), σ\textsubscript{u}\textsuperscript{2} ← var(selected) (ML, elite included); AVS on mult.

\subsection*{3.3 The deterministic map}

Suppose no sample exceeds the elite, and replace the M − 1 selected non-elite samples by a set with exactly the population mean Δ\textsubscript{w} and variance r\textsubscript{w} of the selected tail (relative to the old mean, in units of the old σ\textsubscript{u}) — a moment closure at fixed M — plus the elite at g. With a = 1 − 1/M the new mean is m\textsubscript{1} = aΔ\textsubscript{w} + g/M and the new variance

\begin{center}\begin{tabular*}{\columnwidth}{@{\extracolsep{\fill}}c@{}r@{}}v = a(r\textsubscript{w} + Δ\textsubscript{w}\textsuperscript{2}) + g\textsuperscript{2}/M − m\textsubscript{1}\textsuperscript{2} = a[r\textsubscript{w} + (g − Δ\textsubscript{w})\textsuperscript{2}/M], & (2)\end{tabular*}\end{center}

so the new gap is g′ = (g − m\textsubscript{1})/√v, i.e.

\begin{center}\begin{tabular*}{\columnwidth}{@{\extracolsep{\fill}}c@{}r@{}}g′ = Ψ(g) := √a (g − Δ\textsubscript{w})/√(r\textsubscript{w} + (g − Δ\textsubscript{w})\textsuperscript{2}/M). & (3)\end{tabular*}\end{center}

\subsection*{3.4 Fixed points and the criterion}

Throughout, M ≥ 2, Δ\textsubscript{w} > 0, 0 < r\textsubscript{w} and mult = 1, and the map is considered on the branch g > Δ\textsubscript{w}: the closure of Section 3.3 assumes that the elite lies ahead of the other selected points, whose mean is Δ\textsubscript{w}, so only h = g − Δ\textsubscript{w} > 0 is meaningful. On this branch, fixed points are zeros of F(h) = √a·h/√(r\textsubscript{w} + h\textsuperscript{2}/M) − h − Δ\textsubscript{w}. Since F(0) = −Δ\textsubscript{w} < 0 and F(h) → −∞ as h → +∞, a fixed point with h > 0 exists iff the maximum of F over h > 0 is non-negative. If r\textsubscript{w} ≥ a then F′ < 0 on h > 0 and there is none; if r\textsubscript{w} < a, F′ = 0 gives r\textsubscript{w} + h\textsuperscript{2}/M = a\textsuperscript{1/3}r\textsubscript{w}\textsuperscript{2/3}, whence

\begin{center}\begin{tabular*}{\columnwidth}{@{\extracolsep{\fill}}c@{}r@{}}F\textsubscript{max} = √M (a\textsuperscript{1/3} − r\textsubscript{w}\textsuperscript{1/3})\textsuperscript{3/2} − Δ\textsubscript{w}. & (4)\end{tabular*}\end{center}

\textbf{Proposition 5 (positive fixed points of the closure; locking criterion).} Consider the map (3) on the branch g > Δ\textsubscript{w} and let B = a\textsuperscript{1/3} − (Δ\textsubscript{w}/√M)\textsuperscript{2/3}. If B ≤ 0 the map has no fixed point on this branch for any r\textsubscript{w}. If B > 0, put r\textsubscript{crit} := B\textsuperscript{3} < a: for r\textsubscript{w} < r\textsubscript{crit} (F\textsubscript{max} > 0) there are exactly two fixed points g* < g\textsubscript{s} on the branch, g* unstable (Ψ′(g*) > 1) and g\textsubscript{s} stable (0 < Ψ′(g\textsubscript{s}) < 1), and the iterates of the deterministic map converge to g\textsubscript{s} from any g > g*; for r\textsubscript{w} = r\textsubscript{crit} (F\textsubscript{max} = 0) there is one tangent fixed point with Ψ′ = 1, attracting from above and repelling from below; for r\textsubscript{w} > r\textsubscript{crit} there is none, and Ψ(g) < g for every g > Δ\textsubscript{w}, so the gap decreases for as long as the iterate stays on the branch. Once an iterate leaves the branch (g ≤ Δ\textsubscript{w}), the elite is no longer ahead of the selected points and the closure does not apply. At fixed Δ\textsubscript{w}, ∂r\textsubscript{crit}/∂M > 0 wherever B > 0. \emph{Proof sketch.} On h > 0, F(0) = −Δ\textsubscript{w} < 0 and F → −∞; for r\textsubscript{w} < a the unique maximiser is h\textsubscript{m} = √(M(a\textsuperscript{1/3}r\textsubscript{w}\textsuperscript{2/3} − r\textsubscript{w})), and substitution gives (4), whose sign yields the classification; Ψ is increasing with Ψ′ = F′ + 1, which gives the stability of the two roots and the monotone convergence; ∂B/∂M > 0. □ The real-valued extension of (3) to g < Δ\textsubscript{w} always has a negative fixed point (F(h) → +∞ as h → −∞ while F(−Δ\textsubscript{w}) < 0; for the exponential factor of Table 1, g ≈ −7.4); it lies outside the closure and has no interpretation as a lock. From here on, “fixed point” means a fixed point on the branch g > Δ\textsubscript{w}.

\textbf{Remark (the full algorithm, and metastability).} The equivalence holds inside the one-dimensional model, which is a deterministic closure: the selected non-elite points are replaced by their population moments at fixed M (not an N → ∞ limit, which would remove the 1/M elite term), and no sample is assumed to beat the elite. In the stochastic algorithm a sample beats the elite with a positive probability per generation — negligible for the Gaussian (one of N − 1 draws beyond g\textsubscript{s} = 10.67), but ≈ 0.1 \% per generation for the Laplace, ≈ 1.5 \% for t(5) and ≈ 1.6 \% for the Johnson SU factor at D = 30 (tail probability 1 − G(g\textsubscript{s})\textsuperscript{N−1} of the along-u marginal). Such an event does not end the lock: the overtaking sample lies just beyond g\textsubscript{s}, becomes the new anchor, mult rises once and decays, and the state re-forms. In the D = 30 Sphere runs (Sections 4 and 6.3) the locked runs of t(5) show 1.3 \% overtaking events per generation over generations 60–150 (21 of 29 locked runs have 1–5 such events) and 0/30 leave the plateau; the Johnson SU factor 1.9 \% (9 of 13); the Laplace 0.2 \% (2 of 20) (Supplementary Material S3). Elite locking is therefore a metastable plateau, not an absorbing state, and “locked” in the registered sense (mult ≡ 1 over generations 60–150) undercounts the locked runs of the heavy-tailed factors (t(5): 8 strict, 29 with isolated overtakings). For the full stochastic D-dimensional algorithm, the proposition is neither a necessary nor a sufficient condition for stagnation. It classifies the positive fixed points of the closure; what it supplies for the full algorithm is a quantitative, conditional prediction — a run that sits on a locking plateau should have a gap near g\textsubscript{s}, which Section 4 tests — while whether a run enters or leaves the plateau is not decided by it; Section 5 attributes the difference to the curvature term. Two further cautions. (a) g* is a separatrix only for the deterministic map: with the elite fixed at the top and N = 509, 30/30 stochastic trajectories started at g = 2.0 < g* = 2.33 still rose to ≈ 10.6; the stable fixed point is reproduced (stationary median 10.70 vs 10.67), the unstable one is washed out by sampling noise. (b) The existence half has almost no predictive power for the full algorithm: the half-normal has a fixed point at D = 50 (F\textsubscript{max} = +0.47, g\textsubscript{s} = 11.34), at τ = 0.5 (+0.09) and at N = 1018 (+0.43) yet converges 30/30 in each; Gamma(16) has one at D = 30 (g\textsubscript{s} = 9.09) yet converges 21/30; the Gaussian at D = 10 (4.25) converges 30/30. These cells are direct evidence that the one-dimensional criterion is not sufficient for failure.

With a ≈ 1, r\textsubscript{crit} ≈ (1 − (Δ\textsubscript{w}\textsuperscript{2}/M)\textsuperscript{1/3})\textsuperscript{3}: M = 178, Δ\textsubscript{w} ≈ 1.06 → 0.54; M = 38 → 0.33; M = 376 → 0.63. Figure 1 shows F(h) for five of the eight Table-1 factors with fixed points.

\begin{figure}[!t]\centering\includegraphics[width=\columnwidth]{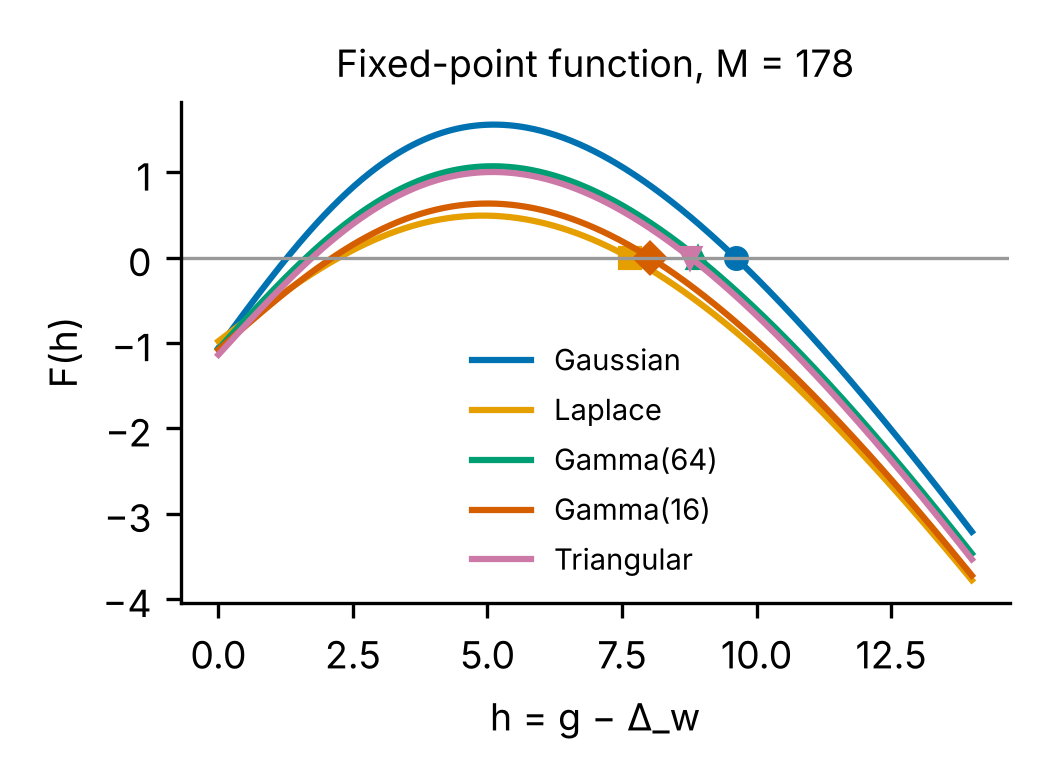}\par
{\footnotesize Fig. 1. The fixed-point function F(h) of Section 3.4 at M = 178 for five of the eight probe factors that have a fixed point; the marker on the zero line is the stable fixed point h\textsubscript{s} = g\textsubscript{s} − Δ\textsubscript{w}.\par}
\end{figure}

\subsection*{3.5 Properties of the locked state}

At g\textsubscript{s} the along-u standard deviation is multiplied each generation by √v(g\textsubscript{s}) = a(g\textsubscript{s} − Δ\textsubscript{w})/g\textsubscript{s} ≈ 1 − Δ\textsubscript{w}/g\textsubscript{s} (Gaussian, D = 30: 0.896). The elite's term in (2), (g\textsubscript{s} − Δ\textsubscript{w})\textsuperscript{2}/M ≈ 0.52 in units of the previous σ\textsubscript{u}\textsuperscript{2}, is 0.64 of the new variance v = 0.80 — one point supplies most of the along-slope variance (measured share 0.55–0.61, the difference being the curvature term omitted by the model, Section 5). Orthogonally, the elite's cross term e\textsubscript{u} e\textsubscript{⊥}/M pulls the mean towards it by Δ\textsubscript{w} g/M ≈ 6 \% of the orthogonal distance per generation (measured 6.6–7.1 \%; ≈ 0 with an isotropic covariance). The curvature term contracts σ\textsubscript{⊥} at a rate governed by q, which self-adjusts so that σ\textsubscript{⊥}\textsuperscript{2} and σ\textsubscript{u} contract at the same speed (measured q rising from ≈ 3 at generation 10 to ≈ 5 at generation 40). In locked runs the gate is open (at D = 30 the median of ι over the runs is 1; Section 8 and Supplementary Material S3), so s = 0.95 there.

\subsection*{3.6 Numerical check}

Figure 2 compares the deterministic map from g = 3.60, the one-dimensional stochastic model (medians of 30 runs: 3.70, 4.54, 5.90, 7.17, 8.54, 9.68, 10.27, 10.54, 10.49, 10.63) and the full EDA (medians of 30 runs: e\textsubscript{u}/σ\textsubscript{u} = 3.60, 9.20, 9.85, 10.00, 10.08, 10.17, 10.29, 10.35 at generations 0, 5, …, 35; per-generation σ\textsubscript{u} ratio 0.889–0.90; mult ≡ 1). The full algorithm rises faster in the first generations (curvature term) and plateaus ≈ 3 \% lower. In the one-dimensional model the factors without a fixed point escape 30/30 and those with one escape 0/30; the marginal Beta(1,3) (F\textsubscript{max} = +0.25) escapes 4/30; with AVS disabled nobody escapes.

\begin{figure}[!t]\centering\includegraphics[width=\columnwidth]{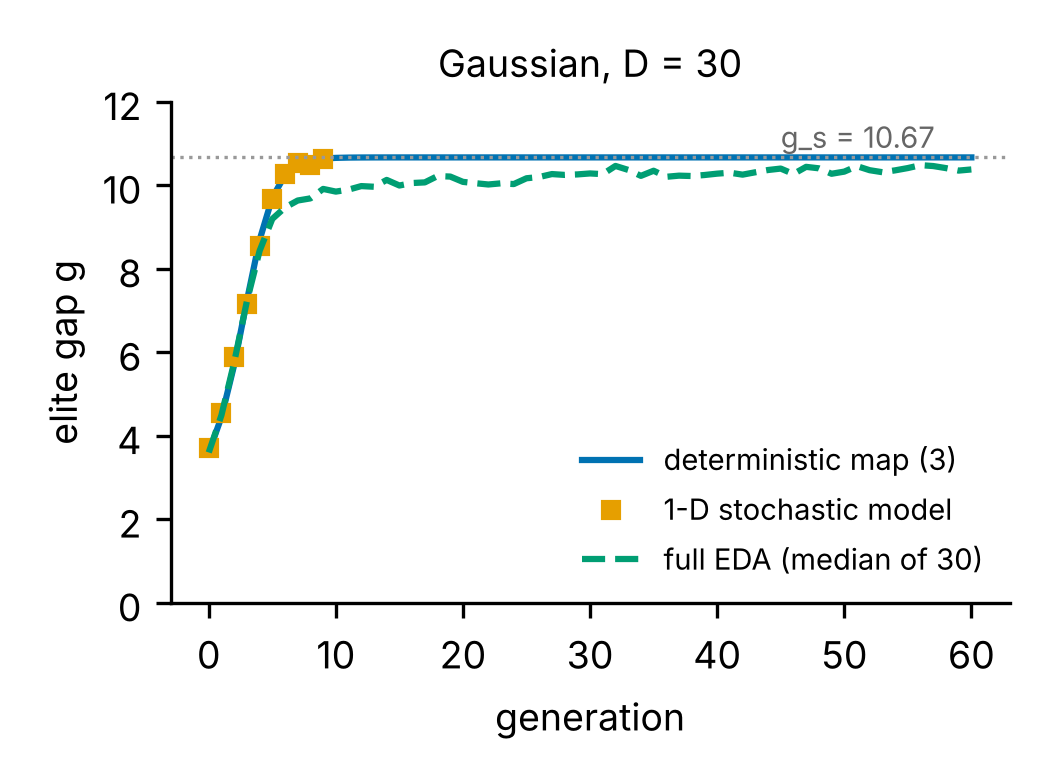}\par
{\footnotesize Fig. 2. Elite gap g for the Gaussian factor at D = 30: deterministic map (3), one-dimensional stochastic model, and the full EDA (median of 30 runs). Dotted: g\textsubscript{s} = 10.67.\par}
\end{figure}

A re-derivation of (2)–(4) from their verbal description by a separate AI agent and a Monte-Carlo reproduction of g\textsubscript{s} (10.70 vs 10.67) are recorded in Supplementary Material S1.

\section*{4. Quantitative validation of g\textsubscript{s}}

\textbf{Registration.} Before any run outside D = 30: in each setting × factor cell with a fixed point, a run is locked if mult ≡ 1 over generations 60–150 (the registered operational definition; Supplementary Material S3 also counts the runs whose only improvements in that window are isolated overtaking events, a count that exceeds it for the heavy-tailed factors); if a cell has ≥ 5 locked runs, the median over those runs of the time-averaged gap over generations 60–150 must lie within ±15 \% of g\textsubscript{s} computed from (Δ\textsubscript{w}, r\textsubscript{w}, M) with no fitted quantity.

\textbf{Result: 20/20 Sphere cells pass, deviations −5.1 … +1.4 \% (Table 2); 10/10 cells on the rotated Ellipsoid (condition number 10\textsuperscript{6}; u taken as the negative-gradient direction at the mean) pass, −4.3 … +3.4 \%; 10/10 cells under a second random stream pass, −6.3 … +3.0 \%.} The Johnson SU factor, added later for Section 6.3, gives +2.6 \% at D = 30 (4 locked runs, below the registered minimum of 5, so not a confirmatory cell) and −0.6 \% at D = 50 (27 locked runs). Figure 3 plots all 40 registered cells.

\begin{table*}[!t]\centering
{\footnotesize \textbf{Table 2. Locked gap on the Sphere (seed 3): measured vs predicted} (deviations computed from unrounded values; predictions from the finite-N Monte-Carlo channel quantities of each setting, as registered).\par}\vspace{4pt}
\begin{adjustbox}{max width=\textwidth}
\begin{tabular}{lcccccc}\hline
Setting & N / M & Factor & Locked runs & Measured & Predicted g\textsubscript{s} & Dev. \\\hline
D = 20 & 285 / 99 & Gaussian & 26 & 7.50 & 7.76 & −3.3 \% \\
D = 20 &  & Gamma(64) & 9 & 6.89 & 7.14 & −3.5 \% \\
D = 50 & 1077 / 376 & Gaussian & 30 & 15.57 & 15.85 & −1.8 \% \\
D = 50 &  & Laplace & 29 & 13.42 & 13.28 & +1.1 \% \\
D = 50 &  & Gamma(64) & 30 & 14.68 & 14.95 & −1.8 \% \\
D = 50 &  & Gamma(16) & 26 & 13.57 & 13.89 & −2.3 \% \\
D = 50 &  & Triangular & 26 & 14.29 & 14.89 & −4.0 \% \\
τ = 0.25 & 509 / 127 & Gaussian & 24 & 8.92 & 9.20 & −3.1 \% \\
τ = 0.25 &  & Gamma(64) & 10 & 8.12 & 8.56 & −5.1 \% \\
τ = 0.5 & 509 / 254 & Gaussian & 30 & 11.94 & 12.13 & −1.6 \% \\
τ = 0.5 &  & Laplace & 30 & 10.94 & 10.80 & +1.4 \% \\
τ = 0.5 &  & Gamma(64) & 30 & 11.24 & 11.39 & −1.3 \% \\
τ = 0.5 &  & Gamma(16) & 28 & 10.37 & 10.45 & −0.8 \% \\
τ = 0.5 &  & Triangular & 25 & 10.12 & 10.45 & −3.1 \% \\
N/2 & 254 / 88 & Gaussian & 18 & 6.97 & 7.26 & −4.1 \% \\
2N & 1018 / 356 & Gaussian & 30 & 15.16 & 15.40 & −1.6 \% \\
2N &  & Laplace & 28 & 12.93 & 12.85 & +0.6 \% \\
2N &  & Gamma(64) & 29 & 14.26 & 14.53 & −1.9 \% \\
2N &  & Gamma(16) & 23 & 13.10 & 13.51 & −3.0 \% \\
2N &  & Triangular & 25 & 13.89 & 14.45 & −3.9 \% \\
\hline\end{tabular}
\end{adjustbox}
\end{table*}

Rotated Ellipsoid, D = 30: Gaussian 10.51 (10.67), Laplace 8.93 (8.63), Gamma(64) 9.85 (9.98), Gamma(16) 8.95 (9.09), Triangular 9.50 (9.92); D = 50: 15.66 (15.85), 13.54 (13.28), 14.81 (14.95), 13.76 (13.89), 14.53 (14.89); 27–30 locked runs per cell. Second stream (seed 11), D = 30: 10.45, 8.89, 9.77, 8.80, 9.30; D = 50: 15.57, 13.40, 14.70, 13.58, 14.31; plateau-leaving counts differ from the first stream by ≤ 3 in all 14 cells.

\begin{figure}[!t]\centering\includegraphics[width=\columnwidth]{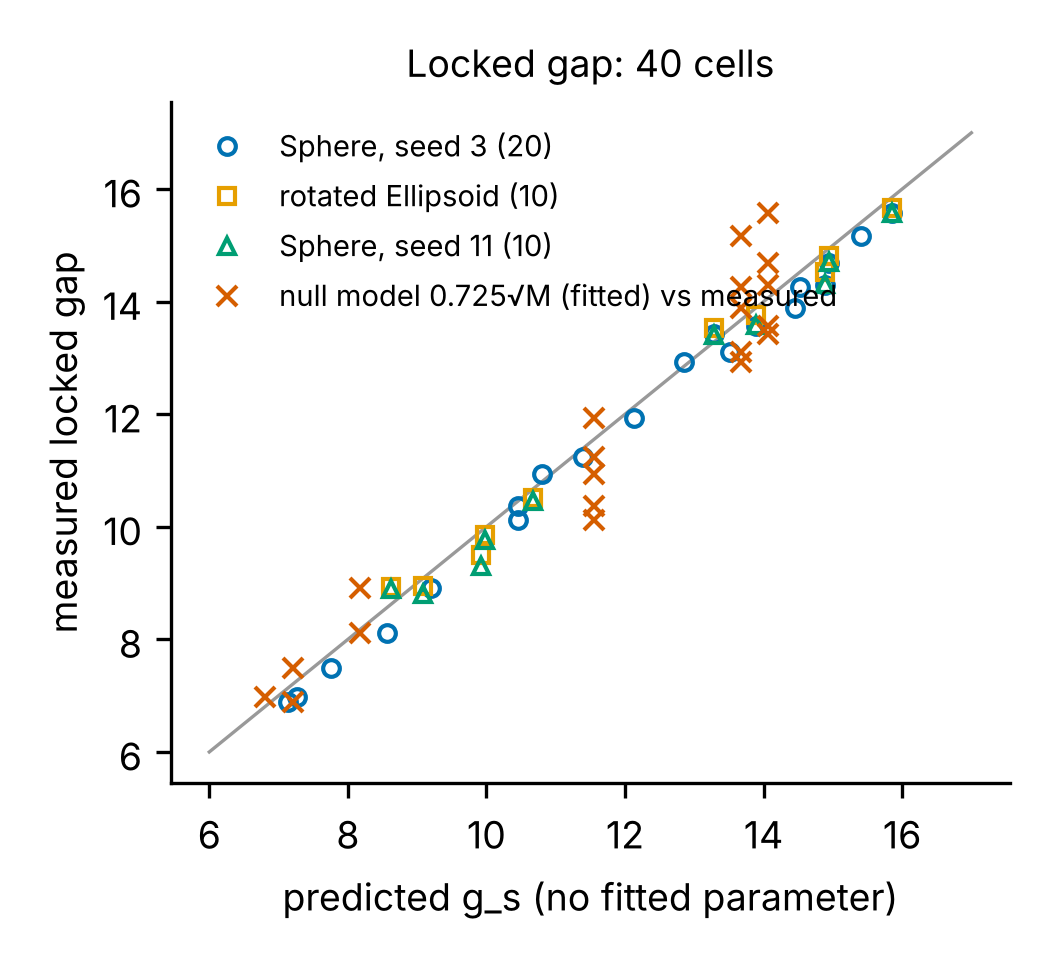}\par
{\footnotesize Fig. 3. Measured locked gap against the parameter-free prediction g\textsubscript{s} in the 40 registered cells (Sphere, first stream; rotated Ellipsoid; Sphere, second stream), and against the fitted one-parameter null model 0.725√M for the 20 Sphere cells (crosses).\par}
\end{figure}

Three remarks. \emph{Conditionality:} the test selects locked runs first and then measures their gap, so it tests “if locked, the gap equals g\textsubscript{s}”, the quantitative half of Proposition 5; the prediction nevertheless contains no information from the measurement. \emph{Tolerance and null model:} the ±15 \% tolerance was set before the runs and is wide — the test that matters is that the parameter-free prediction beats a fitted null model. The tolerance is almost entirely model error: (Δ\textsubscript{w}, r\textsubscript{w}) are Monte-Carlo means over 4 000 populations in this error study (3 000 in the registered grid, for which the half-widths below are about 15 \% larger), and propagating their sampling error into g\textsubscript{s} (bootstrap, B = 2 000) gives 95 \% half-widths of 0.13 \% (Gaussian) to 0.97 \% (Johnson SU) at M = 178 and at most 2.7 \% (Laplace at M = 88, where F\textsubscript{max} is close to zero and g\textsubscript{s} is most sensitive to r\textsubscript{w}); the measured locked gaps have bootstrap half-widths of 0.1–1.6 \% over the locked runs, and in all 20 Table-2 cells the deviation exceeds the measurement half-width, so the −5.1 … +1.4 \% deviations are systematic. Fitting g = c√M to the 20 Sphere cells gives c = 0.725 with deviations (measured − fitted)/fitted of −12.4 … +10.8 \% and mean absolute deviation 5.3 \% against the theory's 2.5 \% (same definition, (measured − predicted)/predicted; ratio 2.2); at fixed M the theory orders the factors (Spearman 1.00, 0.97, 1.00 at D = 50, τ = 0.5, 2N) with the right spread (D = 50: Gaussian 15.85 vs Gamma(16) 13.89 predicted, 15.57 vs 13.57 measured). \emph{Systematic sign:} all but three deviations are negative (−0.8 … −5.1 \%), the direction expected from the omitted curvature term. \emph{Alignment:} the skew is applied along the whitened path direction û while selection acts along v = L\textsuperscript{T}u/‖L\textsuperscript{T}u‖, the image of u in whitened coordinates; in locked runs the measured cos θ = û\textsuperscript{T}v is 0.93–0.94 (median over generations 60–150, Supplementary Material S3), so the along-u marginal is the mixture with effective strength s\textsubscript{eff} = s·cos θ ≈ 0.89 rather than 0.95. Re-computing (Δ\textsubscript{w}, r\textsubscript{w}) at s = 0.89 raises g\textsubscript{s} of the non-Gaussian factors by 4–8 \% (applied to the Table-1 values: Laplace 8.63 → 9.14, t(5) 9.13 → 9.51, Gamma(16) 9.09 → 9.42, Johnson SU 8.22 → 8.84; the Gaussian is unaffected); the measured gaps lie between the two predictions, the alignment effect and the curvature effect being of the same size and opposite sign. Table 2 keeps the registered s = 0.95. The 20 Table-2 cells are those of the 7 × 7 Sphere grid with a fixed point and ≥ 5 locked runs; the exponential has no fixed point in any setting and the half-normal none at D = 20–30, τ = 0.25 or N/2 (it has marginal ones at D = 50, τ = 0.5 and 2N but converges 30/30 there, Section 3.4), D = 10 locks no run, and the remaining fixed-point cells had fewer than five locked runs.

\section*{5. When locking is not fatal: the curvature channel}

The one-dimensional model is \emph{stricter} than the full algorithm: Gamma(16), triangular, Beta(2,5) and Weibull(2) all converge 30/30 (or nearly: Gamma(16) 21/30, with 30/30 leaving the plateau) in the full EDA at D = 30 and score 0/30 in it. The difference is the curvature term of (1), which gives a sample a second way to beat the elite: a smaller orthogonal norm. Escape proceeds in two steps.

\subsection*{5.1 Ignition}

\textbf{Lemma (overtaking).} With λ\textsubscript{D} = √((D − 1)/2), a sample with standardised along-u value x\textsubscript{i} and relative orthogonal norm c\textsubscript{i} = |y\textsubscript{⊥},i|\textsuperscript{2}/((D − 1)σ\textsubscript{⊥}\textsuperscript{2}) beats the elite iff λ\textsubscript{D}(ρ\textsubscript{e} − c\textsubscript{i}) > q(g − x\textsubscript{i}), up to the y\textsubscript{u}\textsuperscript{2} term of (1), whose size relative to the linear term is σ\textsubscript{u}(x\textsubscript{i} + g)/(2R) — about 10σ\textsubscript{u}/R near the lock, i.e. below 10\textsuperscript{\ensuremath{-}2} once σ\textsubscript{u}/R < 10\textsuperscript{\ensuremath{-}3}. \emph{Derivation.} The sample wins iff −2Rσ\textsubscript{u}(x\textsubscript{i} − g) + (D − 1)σ\textsubscript{⊥}\textsuperscript{2}(c\textsubscript{i} − ρ\textsubscript{e}) < 0; divide by √(2(D − 1)) σ\textsubscript{⊥}\textsuperscript{2}. □

Overtaking is therefore possible when the elite's relative orthogonal offset ρ\textsubscript{e} is large, i.e. when the population contracts orthogonally faster than the mean drifts towards the elite. Per-run diagnostics at D = 30 (Sphere, N = 509, six factors × 30 runs; an improvement event is a generation in which mult rises, Supplementary Material S3): in the runs that ignite early (mult ≥ 1.5 by generation 150 — Laplace 10, Gamma(64) 5, Gamma(16) 19 and triangular 19 runs; the Gaussian and t(5) have one each and are not summarised), one generation before the first improvement at generation 5 or later (start-up improvements of generations 0–4 excluded), the factor medians are g = 6.8–8.7, q = 2.4–3.7 and ρ\textsubscript{e} = 3.0–4.4 (single runs 3.9–9.0, 1.8–4.8 and 0.5–5.1), against ρ\textsubscript{e} = 0.50–0.67 (per-run medians 0.2–2.0) in the runs still locked at generation 150, taken at the same generations; 47 of the 53 early-igniting runs exceed the largest such locked value of their factor, and starting the count at generation 10 changes no median by more than 0.3. Once the elite has been overtaken its offset resets (median ρ\textsubscript{e} 0.6–1.0 one generation before mult first reaches 1.5), so the large offset precedes the first overtaking, not the whole ignition. Within Gamma(16) the split is visible at generation 10 (converging runs: median q 2.95, ρ\textsubscript{e} 1.11; failing runs: 4.27, 0.60 — a post-hoc split, reported as exploratory). Why ρ\textsubscript{e} grows has no closed form; this is the one quantitative gap in the mechanism.

\emph{Numerical collapse and re-inflation.} Because the lock contracts σ\textsubscript{u} by ≈ 10 \% per generation, locked runs reach machine precision after ≈ 220–270 generations (σ\textsubscript{u}/R ≈ 3–9 × 10\textsuperscript{\ensuremath{-}16}, R unchanged). Rounding then produces spurious “improvements”, AVS fires and σ\textsubscript{u} is inflated back from ≈ 10\textsuperscript{\ensuremath{-}13}. The first improvement is an artefact; what follows is real dynamics: the re-inflated, still elite-anchored population either re-locks or escapes. In exact arithmetic these runs would stay on the plateau far longer (the Gaussian lock has no visible escape route; the heavy-tailed factors would be overtaken and re-anchored, Section 3.4), so escapes within 800 generations must be split into \emph{early} escapes (ignition with σ\textsubscript{u}/R ≥ 10\textsuperscript{\ensuremath{-}14}, a decade above the artefact cluster) and \emph{re-inflation} escapes. Figure 4 gives the split over three random streams at D = 30: Gaussian 1/0/0 early and 0 re-inflation; Laplace 5/4/7 early, 0 re-inflation; Gamma(64) 5/5/4 early and \textbf{16/17/18} re-inflation; Gamma(16) 20/20/19 and 10/10/11; triangular 19/13/16 and 11/17/14; half-normal and exponential 30 early. The re-inflation is an unplanned perturbation experiment on the locked state: a Gaussian population kicked out of the g\textsubscript{s} state re-locks every time (0/90), a Gamma(64) population escapes in about two thirds of the cases — the same ordering as the early escapes and consistent with the weaker lock (F\textsubscript{max} 1.07 vs 1.56). At D = 30 the early-escape counts (Gaussian ≈ 0, Laplace 4–7, Gamma(64) 4–5, Gamma(16) 19–20, triangular 13–19, half-normal and exponential 30) preserve the broad separation between strongly locked and readily escaping factors that the total plateau-leaving counts show, but not their full ordering: over the three streams the Laplace and Gamma(64) factors have almost the same number of early escapes (16 and 14) and very different totals (16 and 65), because most Gamma(64) escapes within this budget follow numerical re-inflation, and Gamma(16) and the triangular factor both reach 30/30 in total with different early counts. For the other settings only the total count was recorded.

\begin{figure}[!t]\centering\includegraphics[width=\columnwidth]{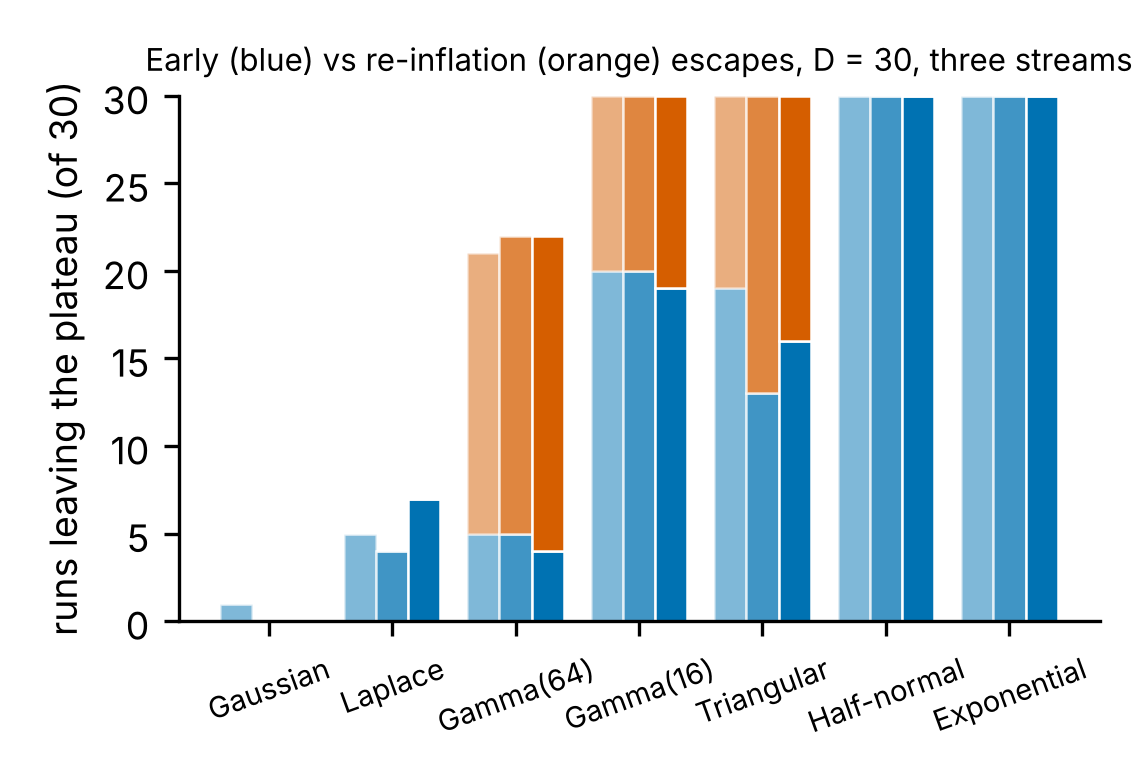}\par
{\footnotesize Fig. 4. Runs leaving the plateau at D = 30 split into early escapes (blue, ignition before numerical collapse) and re-inflation escapes (orange, after collapse to machine precision), for three random streams (bars of increasing opacity).\par}
\end{figure}

\subsection*{5.2 Expansion}

After ignition the algorithm enters a quasi-stationary state with q ≈ 0.5–0.8 (curvature term dominates), mult oscillating in 1.1–2.1, ≈ 50 \% improvement probability per generation (the AVS equilibrium) and g in 0–4. Shrinking the scale by itself produces “improvements” here (smaller |y\textsubscript{⊥}|\textsuperscript{2}), so AVS stabilises the scale rather than expanding it; to escape, genuine progress along u must make σ\textsubscript{u} grow relative to σ\textsubscript{⊥}\textsuperscript{2} so that q recovers. The orthogonal retained-variance ratio in this state is 0.71, the mean of the lowest 35 \% of a χ\textsuperscript{2}\textsubscript{29} (0.73); the along-u ratio, 0.73, is far below the 0.83 of a noisy-truncation formula because the along-u variance is dragged by the anisotropic orthogonal spectrum (eigenvalues spanning four decades) — the reason a two-dimensional reduced model with an isotropic orthogonal part is too lenient (Appendix A).

The per-generation growth rate G\textsubscript{u} of σ\textsubscript{u}\textsuperscript{2} over an expansion window (from ignition to the earlier of 60 generations or 10 \% of the distance covered; the number of escaping runs that ignite and enter the window is 2, 7, 8, 21, 18, 30 and 29 for the seven factors of Table 1 in the order of Table 3; the Laplace has 9 measurable ignitions, 2 of them in runs that do not leave the plateau) was measured on a fresh random stream with the artefact exclusion applied at the first generation with mult ≥ 1.5. Among escaping runs at D = 30 the factor medians are Laplace 1.092 < Gamma(64) 1.134 < Gamma(16) 1.194 < triangular 1.259 < half-normal 1.362 < exponential 1.730 — a Spearman correlation of 1.0 with M\textsubscript{w} = r\textsubscript{w} + Δ\textsubscript{w}\textsuperscript{2} (registered: ≥ 0.9; the ordering also held on the previous stream, 1.057 < 1.207 < 1.259 < 1.357 < 1.77). Within a factor, however, the data do not show that escaping runs expand faster than failing ones: on the previous stream the within-cell direction was reversed wherever both groups existed (the pooled difference was a composition effect across factors), and on the new stream no cell has five runs in both groups. We therefore claim the \emph{factor-level} ordering of the expansion rate and nothing about individual runs. At D = 50 the same factors expand more slowly (Gamma(16) 1.131, triangular 1.166), consistent with the curvature channel weakening with D.

\section*{6. Which factors escape}

\subsection*{6.1 The settings grid}

\begin{table*}[!t]\centering
{\footnotesize \textbf{Table 3. Runs out of 30 that leave the plateau (converge, where different), Sphere, elitism on.}\par}\vspace{4pt}
\begin{adjustbox}{max width=\textwidth}
\begin{tabular}{lcccccccc}\hline
Setting & N / M & Gaussian & Laplace & Gamma(64) & Gamma(16) & Triangular & Half-normal & Exponential \\\hline
D = 10 & 111 / 38 & 30 & 30 & 30 & 30 & 30 & 30 & 30 \\
D = 20 & 285 / 99 & 30 (26) & 30 (27) & 30 & 30 & 30 & 30 & 30 \\
D = 30 & 509 / 178 & 1 & 5 (2) & 21 (5) & 30 (21) & 30 (28) & 30 & 30 \\
D = 50 & 1077 / 376 & 0 & 0 & 0 & 4 & 12 (4) & 30 & 30 \\
τ = 0.25 & 509 / 127 & 17 (5) & 30 (29) & 30 (22) & 30 & 30 & 30 & 30 \\
τ = 0.5 & 509 / 254 & 0 & 0 & 0 & 2 & 14 (5) & 30 & 30 \\
N/2 & 254 / 88 & 0 & 0 & 0 & 0 & 0 & 0 & 0 \\
2N & 1018 / 356 & 0 & 2 (1) & 30 (1) & 30 (12) & 30 (17) & 30 & 30 \\
\hline\end{tabular}
\end{adjustbox}
\end{table*}

(Early escapes at D = 30, i.e. before numerical collapse (Section 5.1): 1, 5, 5, 20, 19, 30, 30. The Gaussian's 1/30 is stream-dependent; a second stream gives 0/30. Because the horizon is fixed at T = 800 generations, the 2N row has twice the function evaluations of the N = 509 rows, and the N/2 row half.)

\subsection*{6.2 Pre-registered predictions}

\emph{Truncation ratio.} Locking strengthens with τ: for the four intermediate factors the counts are non-increasing along τ = 0.25 → 0.35 → 0.5 (Gamma(16) 30/30/2, triangular 30/30/14, Gamma(64) 30/21/0, Laplace 30/5/0). \textbf{4/4.}

\emph{D = 10 is essentially lock-free.} M = 38 gives only a marginal fixed point for the Gaussian (F\textsubscript{max} = +0.14, g\textsubscript{s} = 4.25) and none for the others; all 7 factors 30/30, no run locked. \textbf{7/7.}

\emph{Population size.} The registration predicted that locking strengthens with M along both routes, D20 → D30 → D50 and D30 → 2N. Along D the four sequences are non-increasing (4/4). \textbf{Along N the prediction failed and reversed:} doubling N lets Gamma(64), Gamma(16) and triangular leave the plateau 30/30 (by the registered convergence count the verdict was 5/8 “report as is”; the apparent decrease with N was a speed artefact). The one-dimensional “larger M ⇒ harder to escape” holds when M grows through D and not through N, consistent with the dimension of the curvature channel, not M, being the operative variable (the D route changes N and M together; a design varying D at fixed M is still needed). This reversal is an exploratory finding.

\emph{No elitism.} With elitism off, ≤ 5/30 convergence was predicted in 16 cells (≥ 14 to support, ≤ 11 to refute). \textbf{12/16 — reported as is.} The exceptions are the exponential at D = 10 (22), D = 50 (30), τ = 0.25 (26) and the half-normal at τ = 0.25 (10): with r\textsubscript{w} ≈ 0.9 and improvements almost every generation, AVS's 1/0.9 times r\textsubscript{w} exceeds 1 and the variance does not collapse. “No elitism ⇒ collapse” holds only for r\textsubscript{w} clearly below 1; at D = 30 the five factors tested without elitism (Gaussian, half-normal, Gamma(16), Laplace, Gamma(64)) converge 0, 4, 0, 0, 0 /30 — for them the elite is what makes escape possible at all, \emph{and} what locks.

\emph{Ordering within a setting.} Spearman correlation between M\textsubscript{w} and the plateau-leaving count within each setting with non-constant counts: 0.95 (D = 50), 0.61 (τ = 0.25), 0.95 (τ = 0.5), 0.80 (2N); with r\textsubscript{w} alone 0.73, 0.61, 0.92, 0.40. Positive in all, but M\textsubscript{w} and r\textsubscript{w} are collinear and M\textsubscript{w} only slightly better. We treat M\textsubscript{w} as an \emph{empirical ordering quantity} — it rises with r\textsubscript{w} (harder to satisfy (4), smaller g\textsubscript{s}, easier ignition) and with Δ\textsubscript{w} (faster contraction and drift, larger expansion rate) — not as a derived threshold. (An earlier threshold M\textsubscript{w}* = 1.534 predicted 14/18 cells of nine never-run factors correctly at D = 30, 0 wrong, 4 undetermined near the threshold; in those families M\textsubscript{w} and γ\textsubscript{w} are nearly one-to-one.)

\emph{The Gaussian escapes at τ = 0.25} (17/30): with the smaller selected fraction the observed lock is weaker; the Gaussian is not unable to escape in every setting.

\subsection*{6.3 Forward mass versus retained variance}

To decide whether skewness adds anything beyond r\textsubscript{w}, two r\textsubscript{w}-matched pairs were registered and, because the symmetric members of those pairs are heavy-tailed, a third pair matched on r\textsubscript{w} \emph{and} kurtosis. The registered analysis is Fisher's exact test on the plateau-leaving counts — two-sided with Holm correction over the four cells for the first two pairs, one-sided without correction for the later Johnson SU pair — and the table reports these registered p-values. (Earlier versions reported one-sided p-values with Holm correction within each family: 8.2 × 10\textsuperscript{\ensuremath{-}12}, 1.9 × 10\textsuperscript{\ensuremath{-}6}, 3.4 × 10\textsuperscript{\ensuremath{-}17}, 0.056 and 5.9 × 10\textsuperscript{\ensuremath{-}6}, 0.25; no verdict differs.) The two members of a pair were run with the same seed, so that run i of both starts from the same initial population and uses the same normal variates; the two groups are therefore paired, not the independent samples that Fisher's test assumes. As a sensitivity analysis the last column gives the exact McNemar test on the 30 run pairs (two-sided with Holm correction over the four cells for the first two pairs, one-sided for the third): in no run pair of any cell does the symmetric member leave the plateau while the right-skewed member stays (Supplementary Material S3), and no verdict changes.

\begin{table*}[!t]\centering
{\footnotesize \textbf{Table for Section 6.3. Runs of 30 that leave the plateau in the matched pairs, with the registered Fisher exact test (two-sided with Holm correction over the four cells of the first two pairs; one-sided, uncorrected, for the Johnson SU pair) and the exact McNemar test on the 30 run pairs (same sidedness and correction).}\par}\vspace{4pt}
\begin{adjustbox}{max width=\textwidth}
\begin{tabular}{lcccccc}\hline
Pair (symmetric vs right-skewed) & Matching & D & Symmetric & Right-skewed & p (registered Fisher test) & p (paired, exact McNemar) \\\hline
Laplace vs Gamma(10) & r\textsubscript{w} 0.453 vs 0.451 & 30 & 5 & 30 & 1.6 × 10\textsuperscript{\ensuremath{-}11} & 1.8 × 10\textsuperscript{\ensuremath{-}7} \\
 &  & 50 & 0 & 16 & 3.9 × 10\textsuperscript{\ensuremath{-}6} & 6.1 × 10\textsuperscript{\ensuremath{-}5} \\
t(5) vs Gamma(16) & r\textsubscript{w} 0.418 vs 0.411 & 30 & 0 & 30 & 6.8 × 10\textsuperscript{\ensuremath{-}17} & 7.5 × 10\textsuperscript{\ensuremath{-}9} \\
 &  & 50 & 0 & 4 & 0.11 (n.s.) & 0.125 (n.s.) \\
Laplace vs Johnson SU(−0.2, 1.6) & r\textsubscript{w} 0.453 vs 0.473; κ\textsubscript{4} 3.0 vs 3.25 & 30 & 5 & 23 & 3.0 × 10\textsuperscript{\ensuremath{-}6} & 3.8 × 10\textsuperscript{\ensuremath{-}6} \\
 &  & 50 & 0 & 2 & 0.25 (n.s.) & 0.25 (n.s.) \\
\hline\end{tabular}
\end{adjustbox}
\end{table*}

At D = 30 the right-skewed member leaves the plateau far more often in all three pairs, including the kurtosis-matched one, whose Δ\textsubscript{w} contrast is only 0.029 (1.008 vs 0.979) and whose r\textsubscript{w} differs by 0.020 in favour of the right-skewed member (23 vs 5; the pair matched to 0.002 in r\textsubscript{w} gives 30 vs 5). At D = 50 both members of the last two pairs are deeply locked (Johnson SU 27/30, Laplace 29/30 locked runs) and the differences are not significant. This is consistent with forward mass (Δ\textsubscript{w}) acting beyond r\textsubscript{w} at D = 30, but the comparison does not isolate it: the matching is approximate (r\textsubscript{w} differs by 0.020, 4 \%, in the Johnson SU pair), the escape probability may be steep near the escape boundary, so that this residual difference in retained variance may matter, and the theory itself gives the pairs slightly different locked states (g\textsubscript{s} 8.22 vs 8.63 for the Johnson SU pair). The comparison identifies the right-skewed member as the more frequent escaper, not Δ\textsubscript{w} as the sole cause. The mechanism variables remain (Δ\textsubscript{w}, r\textsubscript{w}), not γ\textsubscript{w}.

\subsection*{6.4 The failure at M/D ≈ 2.9 is consistent with covariance-estimation degeneration}

At N/2 (M = 88, M/D = 2.9) all seven factors fail, including the half-normal and exponential, which are not locked (g ≈ 1.5, mult ≈ 1.52, ≈ 50 \% improvements per generation) but barely move (distance 163 → 153 and → 98 by generation 800, unchanged at 3000); the covariance eigenvalue ratio reaches 10\textsuperscript{6} by generation 250 and 10\textsuperscript{12} later. A registered follow-up scan (N = 300, 350, 380; Figure 5) locates the boundary: from N = 350 (M/D = 4.1) the half-normal and exponential leave the plateau 30/30 while the Gaussian stays at 0; the registered eigenvalue criterion (median ratio ≤ 10\textsuperscript{4}) holds only from N = 380. The transition between M/D = 3.5 and 4.1 is steep. \textbf{M/D ≳ 4 is an empirical premise of the theory} (non-degenerate covariance estimation); the critical ratio depends on D (D = 10 works at M/D = 3.8).

\begin{figure}[!t]\centering\includegraphics[width=\columnwidth]{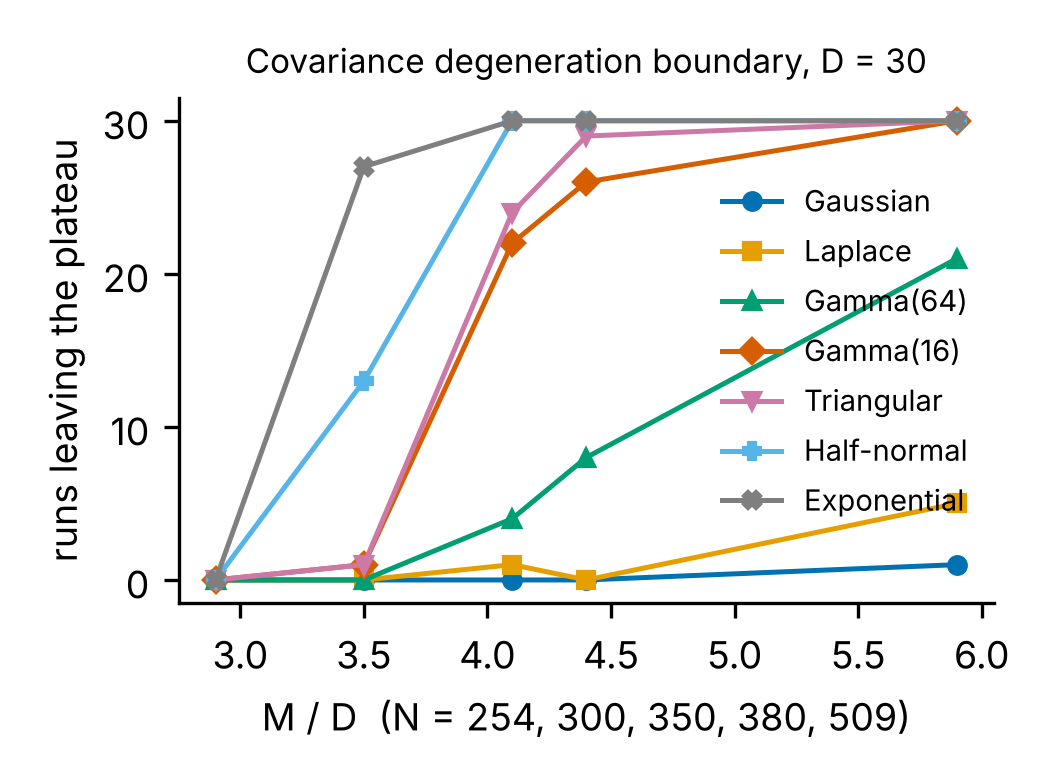}\par
{\footnotesize Fig. 5. Runs leaving the plateau against M/D at D = 30 (N = 254, 300, 350, 380, 509): the covariance-estimation degeneration boundary.\par}
\end{figure}

\section*{7. Implications for other algorithms: eight interventions}

Proposition 5 rests on two premises: an anchor — the elite entering the ML estimate of the along-slope variance — and a scale rule that waits for an improvement. They are premises of the one-dimensional model, not proven necessary conditions for the full algorithm; the eight interventions below test them empirically by removing or adding one of them, all registered with their predictions before being run: in CMA-ES, (1) elite injection with CSA on, (2) CSA off without injection, (3) elite injection with CSA off (Section 7.1); in the EDA, (4) a CSA-controlled scale (7.2), (5) an isotropic covariance, (6) the elite excluded from the estimate, (7) SDR-AVS in place of AVS and (8) the anticipated mean shift (7.3). Section 7.4 summarises them and Section 7.5 tests the design rule they suggest on ten benchmark functions.

\subsection*{7.1 Elite injection into CMA-ES}

A non-elitist CMA-ES has no anchor (its rank-μ update uses the old mean and never re-inserts the best-so-far point) and controls scale by CSA. Earlier, grafting the skewed sampler onto CMA-ES (216 pre-registered tests) found no detectable benefit, and forcing maximal skew was significantly worse in 13 cells — consistent with “skew and explicit step-size control are substitutes” but not an ablation. We therefore modified our own implementation of the tutorial CMA-ES [12] (λ = 4 + ⌊3 ln D⌋, μ = ⌊λ/2⌋, default weights, rank-one and rank-μ updates; no restarts) so that candidate 0 of each generation is replaced by the best-so-far point, optionally with σ frozen at σ\textsubscript{0} = 1 (CSA off; the covariance matrix keeps adapting); far Sphere, x\textsubscript{0} = 0, optimum 30·1, target 10\textsuperscript{\ensuremath{-}8}, budget 10\textsuperscript{6} evaluations, and a stagnation rule modelled on pycma's tolfun (stop when the best value changes by less than 10\textsuperscript{\ensuremath{-}12} relative over 10 + ⌈30D/λ⌉ generations). The first registered prediction — that the anchor alone would slow CMA-ES by ≥ 20 \% — \textbf{failed} (+1.1 \%); the exploratory 2 × 2 that followed was then replicated under registration with new seeds (Table 4).

\begin{table*}[!t]\centering
{\footnotesize \textbf{Table 4. CMA-ES 2 × 2 (seeds 201–230; successes of 30, median evaluations to 10\textsuperscript{\ensuremath{-}8}).} In the registered run of the fourth cell (elite injected, CSA off) all 30 runs were stopped by the stagnation rule — at generations 277–2969 (median 524; final f median 3.56) for D = 30 and at generations 309–1915 (median 692; final f median 17.1) for D = 50; the last column is the same cell re-run with all stopping rules off.\par}\vspace{4pt}
\begin{adjustbox}{max width=\textwidth}
\begin{tabular}{lccccc}\hline
D & Baseline & Elite injected, CSA on & CSA off, no injection & Elite injected, CSA off (registered run) & Elite injected, CSA off (stopping rules off) \\\hline
30 & 30, 5 103.5 & 30, 5 214.5 (+2.2 \%) & 30, 125 432.5 & 0 (all stopped) & \textbf{30}, 77 389 \\
50 & 30, 7 886.5 & 30, 8 480.5 (+7.5 \%) & 30, 395 514.5 & 0 (all stopped) & \textbf{30}, 227 632 \\
\hline\end{tabular}
\end{adjustbox}
\end{table*}

The registered 2 × 2 was first read as “the anchor is fatal when CSA is off” (0/30, Fisher p = 8.5 × 10\textsuperscript{\ensuremath{-}18} against the baseline). A pre-submission review of v4.4 by a second AI system, run at the authors' request (the “external review” below: external to the AI system that carried out the work, not an independent research group), asked whether the stopping rule, not the dynamics, had ended those runs; re-running the fourth cell with every stopping rule disabled (same seeds) gives \textbf{30/30 convergence} at both dimensions, in a median of 77 389 evaluations at D = 30 and 227 632 at D = 50 — the fixed-σ algorithm \emph{without} the anchor needs 1.6–1.7× more. The injected elite does produce a plateau: the best value did not improve for at least 75 (D = 30) or 110 (D = 50) consecutive generations somewhere within the first 277–2969 (D = 30) or 309–1915 (D = 50) generations (which is what the stagnation rule detected), but the rank-one and rank-μ covariance updates — learning-rate updates, not an ML re-estimate — reshape the distribution and the run proceeds. The registered verdict is therefore withdrawn (Supplementary Material S1): in the tested CMA-ES the anchor costs 2–8 \% with CSA on and a long plateau with CSA off, but no persistent lock was observed once all stopping rules were disabled; the third ingredient of the theorem, the ML re-estimate, is absent.

\subsection*{7.2 A CSA-controlled scale in the EDA}

A first attempt multiplied the ML covariance by a CSA factor and was a design error (the ML covariance already re-estimates its scale every generation; the factor shot to ≈ 12 and fell back, no run locked and none converged). The registered redesign separates shape from scale: the ML covariance of the selected set (elite included, anchor retained) is normalised to det = 1 and used as the shape; a separate scale σ\textsuperscript{2} (replacing mult) is initialised to det(C\textsubscript{0})\textsuperscript{1/D} and updated by σ\textsuperscript{2} ← σ\textsuperscript{2}·exp(2(c\textsubscript{p}/d\textsubscript{s})(‖p‖/√D − 1)) with the whitened displacement path, c\textsubscript{p} = 0.3, d\textsubscript{s} = 1 + 2 max(0, √((M − 1)/(D + 1)) − 1) + c\textsubscript{p}, no bounds. Prediction: no locking with or without the elite. Result (D = 30, seed 3): Gaussian and Laplace leave the plateau \textbf{30/30} with elitism on (AVS controls 1/30 and 5/30) and 30/30 with it off (AVS controls collapse); Gamma(16) and half-normal 30/30 in all four cells. Figure 6 shows the Gaussian trajectories: the mean overtakes the elite within ten generations (median g 4.7 → −3.2 → −18 at generations 5, 10, 20 in units of the shape matrix's σ\textsubscript{u}; in units of the actual sampling standard deviation σ·σ\textsubscript{u}, 1.27 → −0.36 → −1.13, since σ\textsuperscript{2} has grown to 14, 79 and 241), σ\textsuperscript{2} rises from 0.75 to ≈ 3 000 by generation 50 and contracts thereafter, the distance falls from 163 to 23 by generation 100 (unchanged at ≈ 161 under AVS), and no g\textsubscript{s} plateau forms. (With the damping d\textsubscript{s} of the tutorial CMA-ES the CSA-scaled EDA is slow near the optimum — median final value 3.5–8.2 × 10\textsuperscript{\ensuremath{-}4} in 800 generations, 0/30 at 10\textsuperscript{\ensuremath{-}8}. The review asked whether the damping was the cause: with d\textsubscript{s}/4 or d\textsubscript{s}/2 all four factors converge 30/30 within 800 generations (median final value ≈ 10\textsuperscript{\ensuremath{-}18} at d\textsubscript{s}/4), with 2d\textsubscript{s} no run even leaves the plateau, and c\textsubscript{p} = 0.1 or 0.6 at d\textsubscript{s} changes little; Supplementary Material S3. The ablation tests locking; the damping must match the generation-by-generation re-estimation of the ML covariance for the variant to be an optimiser, as Section 7.5 uses.)

\begin{figure*}[!t]\centering\includegraphics[width=0.9\textwidth]{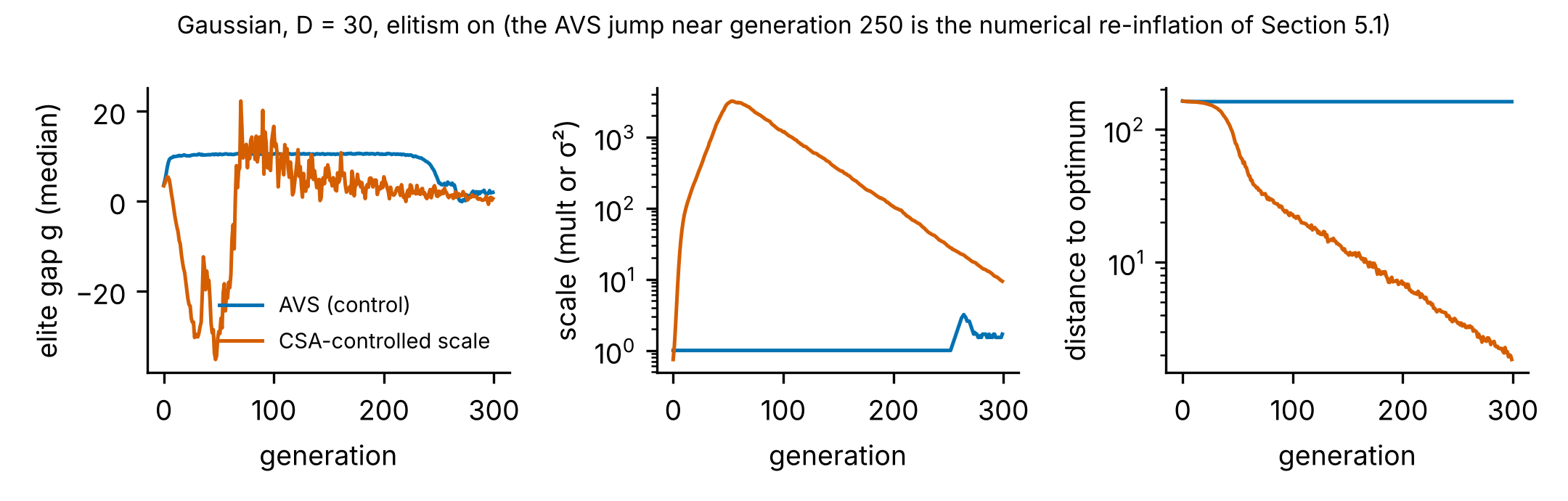}\par
{\footnotesize Fig. 6. Gaussian factor, D = 30, elitism on: median elite gap, scale and distance to the optimum under AVS (control) and under the CSA-controlled scale; the AVS jump near generation 250 is the numerical re-inflation of Section 5.1.\par}
\end{figure*}

\subsection*{7.3 Isotropic covariance, elite excluded, SDR-AVS and AMS}

Four further interventions on the EDA (D = 30, N = 509, seed 3, four factors), with derivations written before the runs; Table 5 and Figure 7.

\begin{table*}[!t]\centering
{\footnotesize \textbf{Table 5. Runs of 30 that leave the plateau / converge / show mult ≡ 1 over generations 60–150} (the registered operational definition of “locked”; a relaxed lock count that also admits runs with 1–5 isolated overtaking events in the window, which is larger for the heavy-tailed factors because an overtaking event resets mult without ending the stall, is given in Supplementary Material S3).\par}\vspace{4pt}
\begin{adjustbox}{max width=\textwidth}
\begin{tabular}{lcccc}\hline
Variant & Gaussian & Laplace & Gamma(16) & Half-normal \\\hline
AVS, ML covariance, elite in estimate (control) & 1 / 1 / 29 & 5 / 2 / 18 & 30 / 21 / 10 & 30 / 30 / 0 \\
Isotropic covariance (tr C/D)·I, elite in mean & \textbf{30 / 30 / 0} & 30 / 30 / 0 & 30 / 30 / 0 & 30 / 30 / 0 \\
Elite in population, excluded from estimate & \textbf{0 / 0 / 30} & 0 / 0 / 30 & 0 / 0 / 30 & 4 / 4 / 26 \\
SDR-AVS instead of AVS & \textbf{0 / 0 / 29} & 2 / 0 / 18 & 30 / 25 / 10 & 30 / 30 / 0 \\
AMS (α = 0.5, δ = 2) added to AVS & \textbf{30 / 30 / 0} & 30 / 30 / 0 & 30 / 30 / 0 & 30 / 30 / 0 \\
\hline\end{tabular}
\end{adjustbox}
\end{table*}

\emph{Isotropic covariance.} The map (3) uses the ML variance \emph{along u}. With C replaced by (tr C/D)·I, σ\textsubscript{u}\textsuperscript{2} becomes the average over all directions, dominated by the D − 1 orthogonal ones, which contract only through weak curvature selection (measured σ\textsubscript{u} ratio 0.950 per generation over generations 10–40, against 0.889 in the lock). The mean advances ≈ Δ\textsubscript{w} σ\textsubscript{u} per generation with σ\textsubscript{u} almost constant, the elite is overtaken within a few generations (median g 4.6–5.9 at generation 10, 0.36–0.48 at generation 20), mult first reaches 1.5 at generation 3–4 and all four factors converge (distance 0.6–0.8 at generation 100). Prediction supported; the alternative “isotropy prevents ignition because it removes the drift towards the elite” is rejected (0 locked runs). (The diagnostic g of this and the next paragraphs is the gap of the elite after evaluation in the coordinates of the estimate that generated the sample, Section 2.1; it is bounded by √(M − 1) only while the elite is not overtaken.) The anchor needs the along-slope ML variance, not merely the elite's presence in the mean. (The Sphere is the most favourable landscape for an isotropic sampler; the point is mechanistic.)

\emph{Elite excluded from the estimate.} With the best-so-far point kept in the population but removed from the ML estimate, the map becomes g′ = (g − Δ\textsubscript{w})/√r\textsubscript{w} = 1.86(g − 1.06) for the Gaussian: its only fixed point (2.29) is unstable, so the gap grows without bound, the elite is never overtaken, AVS never fires and the variance contracts by r\textsubscript{w} — classical collapse with the elite stranded ahead. Measured: median g = 27.5, 150, 2.8 × 10\textsuperscript{3}, 7.7 × 10\textsuperscript{5}, 2.2 × 10\textsuperscript{8}, 2.7 × 10\textsuperscript{12}, 2.8 × 10\textsuperscript{13} at generations 5, 10, 20, 40, 60, 100, 150 (×1.33 per generation = 1/0.752, the measured σ\textsubscript{u} ratio; slower than the one-dimensional 1.86 for the anisotropy reason of Section 5.2), distance unchanged at 162, the half-normal's 4/30 equal to the no-elitism result. \textbf{The g\textsubscript{s} plateau is produced by the elite entering the estimate; removing it yields collapse, not escape.} The registered operational rule for this cell nevertheless returned \emph{refuted}: it defined “locked” as mult ≡ 1, which the collapse state also satisfies (the registration's own derivation says the elite is never beaten there), and predicted a σ\textsubscript{u} ratio < 0.70 (measured 0.752). The rule, not the derivation, was wrong; locking must be defined by the gap plateau.

\emph{SDR-AVS.} Enlarging only when the mean of the improving samples, whitened by L, has a component larger than one in absolute value (the SDR trigger of [6] with threshold 1; shrinking otherwise, bounds as for AVS) changes nothing in the lock, because there are no improvements: Gaussian 29/30 locked with locked gap 10.44 (g\textsubscript{s} 10.67, −2.1 \%), 0 leave; Laplace 18 locked, 2 leave. In these runs AVS and SDR-AVS lock alike: the locked-run counts and the locked gaps are identical (the runs share the random stream, and the two rules can differ only at an improvement that fails the SDR trigger), although the escape counts differ slightly (Table 5).

\emph{Anticipated mean shift.} AMS [7] shifts some of the new samples by δ = 2 times the last mean displacement before evaluation; we shift half of the N − 1 new samples, whereas AMaLGaM shifts 0.5τ·N of them (89 at N = 509, i.e. 17.5 \% of our new samples; the review pointed out the difference, and Section 7.5 reports both counts). In the lock the displacement is ≈ Δ\textsubscript{w} σ\textsubscript{u}, so the shifted samples land ≈ 2Δ\textsubscript{w} σ\textsubscript{u} ahead; the registration estimated Δ\textsubscript{eff} ≈ 2.2–3 in (4) and predicted that the fixed point disappears — an inference that is only valid above the threshold √M(a\textsuperscript{1/3} − r\textsubscript{w}\textsuperscript{1/3})\textsuperscript{3/2} = 2.62 (at Δ\textsubscript{eff} = 2.2 the fixed point still exists, F\textsubscript{max} = +0.42), and AMS also changes the variance and the history dependence of the sample, so (4) does not strictly apply; the prediction stands as a registered guess, not a derivation. Measured: no run locked, mult first reaches 1.5 at generation 3–4, median g 104–145 at generation 5 (a shifted sample is the new elite, far ahead in the old sampling coordinates) and a median of 0.7–0.8 over generations 20–100, all four factors 30/30 converged; with AMaLGaM's own fraction the four cells give the same 30/30 with no locked run. Supported, and stronger than estimated: AMS removes the lock completely. Within our reference EDA this suggests why an AMaLGaM-type algorithm does not stall on slopes — not primarily through SDR-AVS, which locks like AVS here, but through AMS, a displacement rule that does not wait for an improvement (it leaves the AVS trigger in place and adds motion); AMaLGaM itself was not run. Among the interventions tested, AMS is the simplest repair for an elitist ML EDA of this family.

\begin{figure}[!t]\centering\includegraphics[width=\columnwidth]{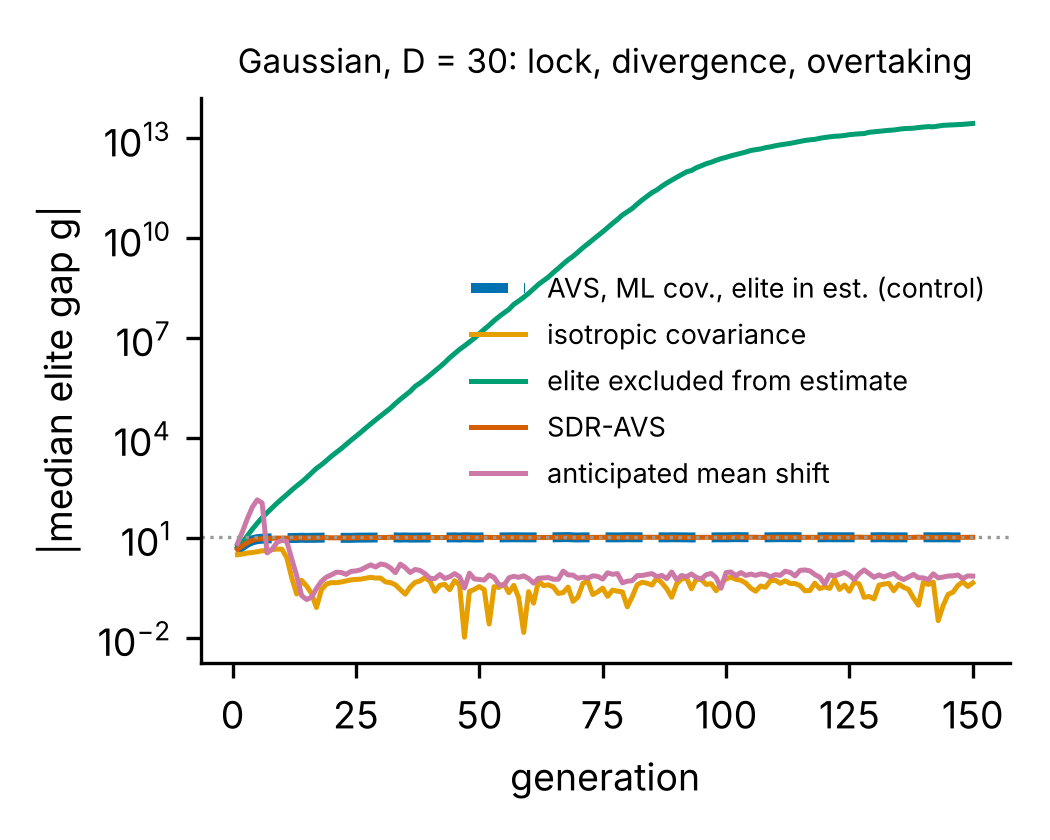}\par
{\footnotesize Fig. 7. Gaussian factor, D = 30: |median elite gap| (sign lost; the AMS and isotropic curves cross zero near generation 10, Section 7.3) under the control and the four interventions of Table 5 — plateau at g\textsubscript{s} (control, SDR-AVS), geometric divergence (elite excluded), overtaking within a few generations (isotropic covariance, AMS).\par}
\end{figure}

\subsection*{7.4 Summary of the interventions}

Remove the along-slope ML variance (isotropic covariance), the anchor (elite excluded — at the price of collapse), the dependence of the scale on improvement (CSA scale) or add motion that does not wait for one (AMS), and locking disappears; keep all of them (AVS, SDR-AVS) and it appears with the predicted gap; inject the anchor into an algorithm that has no ML estimate (CMA-ES) and it costs a few per cent with step-size adaptation on and a long plateau — not a lock — with it off. These are experimental results about one reference implementation, consistent with the premises of the theorem; they do not prove that the two premises are necessary for every elitist EDA. Eight interventions, two algorithm families, one function and — for the EDA interventions — one dimension and one random stream (Section 9).

\subsection*{7.5 A design rule and its benchmark check}

The theorem suggests a rule: \emph{in an elitist ML Gaussian EDA, do not let the scale wait for an improvement.} We registered it in the form “replace AVS by a CSA-controlled scale or add AMS” with two predictions, and tested the three variants (AVS, CSA scale, AMS) with three factors (Gaussian, Laplace, half-normal) on the far-start functions of our preceding study, an unpublished feasibility study of the gated sampler whose data are kept with the archive (Sphere, rotated Ellipsoid, Rosenbrock, rotated Rastrigin; D = 30, N = 509, T = 800, optimum at 30·\textbf{1}) and on six centred benchmarks (Sphere, rotated Ellipsoid, Rosenbrock, Rastrigin, rotated Rastrigin, Ackley; uniform initialisation in the standard boxes, T = 589). Tables 6 and 7 give the counts.

\begin{table*}[!t]\centering
{\footnotesize \textbf{Table 6. Design-rule check, far start (30 runs per cell; success = f < 10\textsuperscript{\ensuremath{-}8} within T = 800; in brackets: runs with final f < 1).} AMS shifts either half of the new samples or 0.5τN of them, AMaLGaM's number. † Added after the external review (registered before being run, Supplementary Material S1); the centred suite of Table 7 was not re-run for these two columns.\par}\vspace{4pt}
\begin{adjustbox}{max width=\textwidth}
\begin{tabular}{lcccccc}\hline
Function & Factor & AVS & CSA scale (d\textsubscript{s}) & CSA scale (d\textsubscript{s}/4)† & AMS, ½ of new samples & AMS, 0.5τN samples† \\\hline
Sphere & Gaussian & 1 (1) & 0 (30) & 30 (30) & 30 (30) & 30 (30) \\
 & Laplace & 2 (5) & 0 (30) & 30 (30) & 30 (30) & 30 (30) \\
 & Half-normal & 30 (30) & 0 (30) & 30 (30) & 30 (30) & 30 (30) \\
Rotated Ellipsoid & Gaussian & 0 (3) & 0 (0) & 30 (30) & 30 (30) & 30 (30) \\
 & Laplace & 1 (1) & 0 (0) & 30 (30) & 30 (30) & 30 (30) \\
 & Half-normal & 30 (30) & 0 (2) & 30 (30) & 30 (30) & 30 (30) \\
Rosenbrock & Gaussian & 0 (0) & 0 (0) & 0 (0) & 28 (29) & 29 (30) \\
 & Laplace & 0 (0) & 0 (0) & 0 (0) & 29 (29) & 16 (30) \\
 & Half-normal & 7 (25) & 0 (0) & 0 (0) & 30 (30) & 27 (30) \\
Rotated Rastrigin & Gaussian & 1 (2) & 0 (0) & 0 (0) & 0 (0) & 1 (1) \\
 & Laplace & 0 (2) & 0 (0) & 0 (0) & 0 (0) & 0 (1) \\
 & Half-normal & 0 (4) & 0 (0) & 0 (0) & 0 (0) & 0 (0) \\
\hline\end{tabular}
\end{adjustbox}
\end{table*}

\begin{table*}[!t]\centering
{\footnotesize \textbf{Table 7. Design-rule check, centred benchmarks (uniform initialisation in the standard boxes, T = 589; success = f < 10\textsuperscript{\ensuremath{-}8} within T; successes of 30 for the Gaussian / Laplace / half-normal factor).}\par}\vspace{4pt}
\begin{adjustbox}{max width=\textwidth}
\begin{tabular}{lccc}\hline
Function & AVS & CSA scale (d\textsubscript{s}) & AMS, ½ of new samples \\\hline
f1 Sphere, f2 rotated Ellipsoid, f6 Ackley & 30 / 30 / 30 each & 0 / 0 / 0 each (f1, f6: all 30 below 1) & 30 / 30 / 30 each \\
f3 Rosenbrock & 0 / 0 / 0 (medians 9.3, 10.8, 4.3) & 0 / 0 / 0 (median 26) & 14 / 13 / 9 (all 30 below 1) \\
f4 Rastrigin, f5 rotated Rastrigin & 3, 0 / 3, 1 / 2, 0 & 0 everywhere & 0 everywhere \\
\hline\end{tabular}
\end{adjustbox}
\end{table*}

\emph{Registered verdicts.} Both predictions fail by their rules. P1 asked each rule variant to leave the plateau at least as often as AVS in the eight Gaussian/Laplace far-start cells and to converge in ≥ 28/30 on the two quadratics: the CSA scale leaves the plateau on the Sphere (30/30, as in Section 7.2) but nowhere else and converges in 0/30 everywhere; AMS converges 30/30 on the quadratics and leaves the plateau more often than AVS in 6 of 8 cells, but on the rotated Rastrigin it leaves in 0 against AVS's 2. P2 asked both variants to lose at most 3 successes against AVS on the three centred functions the registration called unimodal (f1 Sphere, f2 rotated Ellipsoid, f3 Rosenbrock): AMS satisfies it in 9/9 combinations, the CSA scale in 3/9 (the three f3 cells, where AVS itself has 0/30; it does not reach 10\textsuperscript{\ensuremath{-}8} on f1 or f2 within T).

\emph{What the data show.} The registered CSA-scale variant removes the improvement trigger and nothing else, and with the CMA-ES damping it is too slow: the lock is gone on the Sphere (30/30 below 1) but no run converges and the rotated Ellipsoid is not even left. Two additions made after the review (†) change the reading. With the damping divided by four, the CSA scale converges 30/30 on the far-start Sphere and rotated Ellipsoid for all three factors — the same as AMS — but 0/30 on the far-start Rosenbrock, where AMS reaches 28–30/30 (29/16/27 with AMaLGaM's smaller number of shifted samples, which is slower on this function and equal elsewhere within 3). AMS also matches AVS on the centred Sphere, Ellipsoid and Ackley, and on the centred Rosenbrock reaches f < 1 in 30/30 (AVS 0/30) and 10\textsuperscript{\ensuremath{-}8} in 9–14/30. Both variants lose the 0–3 successes AVS has on the multimodal Rastrigin (centred f4: 3, 3, 2 → 0; f5: 0, 1, 0 → 0; far start: 1, 0, 0 → 0 or 1) — with 30 runs these are differences of at most three counts, reported as observed. The data therefore suggest two ways to address the lock within the studied EDA family: \emph{control the scale independently of improvement events} — a CSA-controlled scale with damping matched to the ML re-estimation — or \emph{add directed motion that does not wait for an improvement} — AMS, which leaves the AVS trigger in place. Either restores convergence on the tested far-start quadratics, where AVS converges in 0–2/30 with the locking factors (Gaussian and Laplace; the half-normal factor converges 30/30 under AVS). Of the two repairs, only AMS also converges on the tested far-start Rosenbrock function (28–30/30, against 0/30 for the damped CSA scale and 0, 0 and 7/30 for AVS). The theorem motivates the first observation; the second is empirical [7], and the performance of both repairs outside the tested settings remains open.

\section*{8. The maturity gate as a switch-off safeguard}

The maturity statistic m (Section 2.1) and its gate ι were originally motivated as a detector of stagnation that “turns skew on when needed”. The evidence supports a narrower and, we think, more useful reading.

\begin{enumerate}
\item \textbf{Calibration.} Proposition 3 covers weighted sums of fresh samples with a fixed whitening; for the implemented, self-normalised statistic the evidence is the simulation reported with it in Section 2.2: under neutral selection E m stays within about 2 \% of 1 for the Gaussian, half-normal and exponential factors (with the gate forced open the skewed factors lower it by 1–2 \%), so exchanging the factor shifts the calibration of the gate by about 2 \% at most.
\item \textbf{The gate protects against the local cost of large skew.} For the same factor, “always skewed” versus “maturity-gated” was compared on the benchmark suites of the preceding study (pre-registered, Holm-corrected): Gamma(0.5) is significantly worse when forced in 8 items (3 far-start generation counts, one of them at D = 10; 4 final values on centred benchmarks including Rosenbrock and Ackley; 1 local-convergence generation count at D = 10) and better in 0; the exponential shows 0 significant items; the half-normal 0. In CMA-ES the forced Gamma(0.5) was worse in 13 cells, the gated version in 0. The protective value is therefore established for γ\textsubscript{w} ≈ 2.8 and not detected for γ\textsubscript{w} ≤ 2.
\item \textbf{The statistic does not detect locking} (exploratory observation). In locked runs the gate is open: at D = 30 the median of ι over the 30 runs is 1 at every generation from 2 to 256 for the Laplace factor and from 2 to 262 for t(5), i.e. until the numerical collapse of Section 5.1, although the population has covered only 2 \% of the distance; and a skew direction exists (ι > 0) in every generation 60–150 of every locked run of the Laplace, t(5) and Gamma(16) factors. But the gate is equally open in a population that advances: for the half-normal the median ι is 1 through generation 66, by which the mean has covered 35 \% of the distance, and for Weibull(1.5) through generation 46. It closes only as an escaping population approaches the optimum (half-normal: 0.21 at generation 90 and at most 0.006 from generation 93 on, with 98 \% of the distance covered at generation 100; over generations 60–150 its ι is 0 in 60 \% of the run-generations; Supplementary Material S3). ι = 1 means “the mean keeps moving consistently”, which holds both for a fast-advancing population and for a locked one, whose mean still creeps towards the elite by about one standard deviation per generation in whitened units. What breaks the lock is a factor with large r\textsubscript{w} (and Δ\textsubscript{w}), not the gate. Continuous shaping by maturity has no independent effect either: in the preceding study the maturity-shaped sampler beat a fixed Gamma(0.5) by only 10 and 2 generations.
\end{enumerate}

We therefore describe the maturity gate as a \textbf{switch-off safeguard}: it keeps skew on far from the optimum (under neutral selection the skew biases the simulated statistic by about 2 \% at most, item 1; under actual selection no guarantee is claimed) and switches it off near the optimum, where a strongly skewed factor pays a kurtosis penalty (Appendix A). Its value grows with γ\textsubscript{w} and is currently significant only for Gamma(0.5). In the locked runs for which the gate was recorded (D = 30, item 3; the Gaussian baseline has ι ≡ 0 by construction) the gate was open and played no role in the lock; in runs that escape, and on the centred benchmarks of Section 7.5, it closes as the population matures. The section is kept because the gated sampler is the algorithm under study and because Proposition 3 and this calibration are what can be said about its statistic.

\section*{9. Limitations}

\begin{itemize}
\item \textbf{Scope of the theorem.} Proposition 5 is a statement about a deterministic closure of the along-slope dynamics at fixed M, on the branch where the elite is ahead of the selected points (g > Δ\textsubscript{w}); it is neither a necessary nor a sufficient condition for stagnation of the full algorithm and does not establish an absorbing state of the stochastic algorithm (the lock is metastable, Section 3.4), and the “two premises” become necessary conditions only within that model — their role in the full algorithm is supported by the interventions of Section 7, not proven.
\item \textbf{Empirical premise M/D ≳ 4.} Below it the ML covariance degenerates (Section 6.4); the critical ratio depends on D and was not mapped; D, N and M were not varied independently (the D route changes all three), so the attribution of the escape difference to the dimension of the curvature channel rests on the N route alone.
\item \textbf{Landscape.} The theorem assumes a locally linear slope with a curvature term; it was validated on the Sphere and a rotated Ellipsoid. Multimodal functions and curved valleys are outside its scope.
\item \textbf{Horizon and arithmetic.} T = 800 mixes locked with slow runs (hence the plateau-leaving count) and gives the 2N row of Table 3 twice the evaluations of the N row; locked runs reach machine precision at ≈ 220–270 generations and may re-inflate (Section 5.1); early-escape counts are reported alongside at D = 30.
\item \textbf{Random streams.} The settings grid uses one base seed; the D = 30/50 rows were replicated on three further streams (14/14 cells within ±3 on the second; 10 of 11 within ±4 on the third; the fourth differs by up to 6 in one D = 50 cell, triangular 18 vs 12) — the plateau-leaving counts of the intermediate factors at D = 50 fluctuate by 4–6 between streams, and the τ- and N-varied rows and the EDA interventions remain single-stream. Within a setting all factors and variants were run with the same seed (identical initial populations and normal variates), so the counts of different factors or variants in a row of Tables 3, 5, 6 and 7 are paired rather than independent samples (Section 6.3 gives a paired analysis for the matched pairs).
\item \textbf{Channel quantities.} (Δ\textsubscript{w}, r\textsubscript{w}) are finite-N Monte-Carlo estimates, except that the Gaussian at the default setting uses the population closed form (the 0.13 \% quoted for it in Section 4 is the error a Monte-Carlo estimate would have, for comparison), whereas the Gaussian predictions at the other settings use the registered finite-N estimates, which differ from the population values by at most 0.5 \% in g\textsubscript{s} for M ≥ 88 (Supplementary Material S3); their propagated error in g\textsubscript{s} is ≤ 1 \% at M = 178 and ≤ 2.7 \% at M = 88 (Section 4), and the registered criterion of < 0.5 \% for every probe factor was not met for Laplace (0.53 \%), t(5) (0.71 \%) and Johnson SU (0.97 \%); eight of the ten probe factors of Table 1 (seven of the nine in the error study, which omits Gamma(10)) have a fixed point at D = 30. The quantities are the moments of the M largest of N draws at s = 0.95; the locked state uses the M − 1 largest of N − 1 non-elite draws and an effective strength s·cos θ ≈ 0.89 (Section 4), two approximations of the same order as the observed deviations; neither is bounded analytically.
\item \textbf{Design rule.} The benchmark check (Section 7.5) refuted the registered form of the rule; the two columns added after the review (CSA scale with d\textsubscript{s}/4, AMS with AMaLGaM's fraction) were registered before being run but are not part of the original design. All counts are of 30 runs on one random stream (a 30/30 has a 95 \% binomial interval of [88 \%, 100 \%], a 0/30 of [0, 12 \%]); differences of 1–3 on Rastrigin are observations, not established costs; and only success counts were compared, not evaluations to the target.
\item \textbf{Open mechanism.} Why ρ\textsubscript{e} grows before ignition has no closed form; the expansion phase has a factor-level ordering but no criterion; the two reduced models bracket the full algorithm without predicting it (Appendix A).
\item \textbf{Availability and verification.} The registration files, programs and raw data are kept by the authors and are not yet public, so the timing of the registrations and the re-computations cannot at present be checked from the public record; a public, versioned archive is in preparation. The re-computations and the two pre-submission reviews were carried out by AI systems under the first author's direction, not by an independent research group; the cross-platform re-runs were carried out by a co-author (Supplementary Material S1, S2).
\item \textbf{Registration record.} Supplementary Material S1 lists every registered item with its original rule and verdict. Among them, the N-route of the population-size prediction, the first expansion-rate measurement (contaminated by the numerical artefact), the first EDA step-size ablation (a design error), the elite-injection slowdown in CMA-ES, both predictions of the design-rule check, the channel-error criterion of 0.5 \% and — on re-examination after the review — the “fatal” verdict of the CMA-ES cell with CSA off failed or were withdrawn; the elite-excluded cell returned refuted on an operational rule that conflated two states. All are reported in place; none was re-labelled.
\end{itemize}

\section*{10. Conclusion}

In elitist ML Gaussian EDAs with an improvement-triggered scaling rule, far-from-optimum stagnation is elite locking rather than classical variance collapse: the along-slope variance still contracts geometrically, but around an anchor — the elite inside the ML estimate — so that the standardised gap converges to a predictable g\textsubscript{s} and the scaling rule is triggered rarely and briefly. The locked state is characterised in closed form through (Δ\textsubscript{w}, r\textsubscript{w}, M) and verified without fitted parameters across dimensions, truncation ratios, population sizes, two landscapes and two random streams. Whether the metastable locked state is entered or left is decided by the curvature channel; raising the dimension strengthens the lock, and doubling the population weakens it for the intermediate factors. Eight interventions in two algorithm families give the two premises of the theorem an operational meaning for this family: when the elite enters the along-slope ML estimate, either the scale should be controlled independently of improvement events (a CSA-controlled scale with adequate damping) or directed motion that does not wait for an improvement should be added (AMaLGaM's anticipated mean shift); of these two repairs, only AMS also converged on the tested far-start Rosenbrock function. The pre-registered benchmark check shows 30/30 against 0–2/30 for AVS (locking factors) on the far-start quadratics for both repairs, 28–30/30 against 0–7/30 on the far-start Rosenbrock for AMS alone, for AMS no loss in the success count on the centred Sphere, Ellipsoid and Ackley (the damped CSA scale was not run on the centred suite), and a loss of the few successes AVS has on Rastrigin. A skewed factor helps an elitist ML EDA not because it is skewed but because its selected tail carries more retained variance and more mass ahead of the mean. Several questions are left for further work. The criterion is proved for a deterministic closure on its positive branch and is neither necessary nor sufficient for stagnation of the full algorithm; escape through the curvature term is characterised but not yet reduced to a criterion; the experiments concern reference implementations of our own, mostly on far-start slopes of quadratic functions and on a single random stream; and the materials behind the registrations are not yet public (Section 9).

\section*{Appendix A. Reduced models and the one-generation progress formula}

\emph{A.1 One-dimensional model.} Section 3.2; strict (no orthogonal channel). \emph{A.2 Two-dimensional model} (u–v plane with 2 × 2 covariance, isotropic remainder, cross term, re-pointing rotation, elite re-basing, objective evaluated as −2R y\textsubscript{u} + … to avoid cancellation): correct locked state (Gaussian g = 9.0–9.5, q ≈ 2) but keeps 0.84–0.86 of σ\textsubscript{u}\textsuperscript{2} per generation in the expansion phase against 0.73 in the full EDA, so Laplace, t(5) and Gamma(64) also escape and the D = 20 Gaussian escapes 30/30: too lenient. The full EDA's convergence count lies between the two models (±2) in 45/49 settings.

\emph{A.3 One-generation progress (second-order Cornish–Fisher).} With u aligned with the gradient, large-population truncation at ratio τ, c = Φ\textsuperscript{\ensuremath{-}1}(1 − τ), and γ, κ the skewness and excess kurtosis of the along-gradient marginal: Δ ≈ (φ(c)/τ)[1 + γc/6 + κ(c\textsuperscript{2} − 1)/24 − γ\textsuperscript{2}(2c\textsuperscript{2} − 1)/36]. In this family γ ∝ s\textsuperscript{3} and κ ∝ s\textsuperscript{4}, so the discarded fifth-cumulant term (∝ s\textsuperscript{5}) is of lower order than the retained γ\textsuperscript{2} term (∝ s\textsuperscript{6}) and the truncation is not asymptotically consistent; at s = 0.95 the kurtosis term alone is −34.7 \% for Gamma(0.5). Numerically (τ = 0.35, gain over the Gaussian): half-normal +4.4 \% predicted vs +4.7 \% simulated; exponential −0.6 \% vs −1.1 \%; Gamma(0.5) −7.6 \% vs −7.0 \%. Larger skew \emph{reduces} the one-generation progress, mainly through kurtosis — the local cost the maturity gate removes.

\section*{Supplementary Material}

Appended after the references: \textbf{S1 Registration record} (every registered prediction with its decision rule and verdict; the re-computations), \textbf{S2 Reproducibility} (reference implementation, switches, software versions, archive contents, cross-platform re-run), \textbf{S3 Quantities added after the external review} (overtaking counts, locked-run counts under two definitions, alignment, neutral-selection calibration, CSA-scale damping, CMA-ES without stopping rules; added in v9: the Gaussian channel quantities under both conventions, gate statistics, the paired analysis of Section 6.3), \textbf{S4 Changes made after the external review} and \textbf{S5–S9 Changes v4.5 → v5, v5 → v6, v6 → v7, v7 → v8 and v8 → v9}.

\section*{Data and Code Availability}

The registration files, the programs (the Python reference implementation, the C99 implementation and the analysis scripts) and the raw per-generation data of every run are kept by the authors (Supplementary Material S2). They are not yet publicly available, so the timing of the registrations and the re-computations described in Supplementary Material S1 cannot at present be checked from the public record. A public, versioned archive is in preparation.

\section*{Acknowledgment}

The original idea of this work was proposed by Professor ZHANG Jun. Under Professor Zhang's direction, an AI system was used to implement the algorithm code and help prepare the manuscript. The other authors ran the experiments and checked the code, the results and the text. The authors take full responsibility for the content.

\clearpage
\section*{Supplementary Material}
\section*{S1. Registration record}

Every confirmatory claim was written down with its decision rule before the corresponding runs; exploratory results are labelled as such in the main text. This registration is an internal record of the authors (dated files in the authors' project folder); it was not deposited with a third-party registry and is not yet public, so its timing cannot at present be verified from public sources. Verdicts by the registered rules: g\textsubscript{s} validation 20/20 (support); τ-ordering 4/4; D = 10 lock-free 7/7; population size 5/8 by convergence count (“report as is”; N-route reversed by plateau-leaving count); no elitism 12/16 (“report as is”); within-setting ordering 5/5 by convergence count (4/4 by plateau-leaving count); Ellipsoid g\textsubscript{s} 10/10; second stream 14/14 and 10/10; r\textsubscript{w}-matched pairs 3/4; M/D scan “largely supported” (N* = 350); first expansion measurement refuted (definition contaminated by the numerical artefact); second expansion measurement “supported” by its rule but shown to be a composition effect (exploratory); third (strict, factor-level) supported, Spearman 1.0; first EDA step-size ablation “design error”; CSA-scale ablation supported (H: locking needs anchor and improvement-dependent scale); CMA-ES injection slowdown refuted; 2 × 2 replication “supported” at D = 30 and 50 by its rule, but the fourth cell (injection with CSA off, 0/30) was ended by the stagnation stopping rule of our implementation, and a re-run after the external review (a pre-submission review of v4.4 by a second AI system, 64 items, run at the authors' request; “external” means external to the AI system that carried out the work, not an independent research group) with every stopping rule disabled converges 30/30 at both dimensions — the registered verdict is withdrawn (Section 7.1; registration V2 below); isotropic covariance supported; elite excluded refuted on the operational rule (derivation borne out); SDR-AVS supported; AMS supported; kurtosis-matched pair partially supported (D = 30 yes, D = 50 n.s.); design-rule benchmark check refuted on both registered predictions (the CSA-scale member of the rule does not converge; AMS leaves the plateau less often than AVS on the rotated Rastrigin) and re-read as separating the two variants (Section 7.5); channel-quantity error propagation: registered criterion (< 0.5 \% for every probe factor at M = 178) not met for Laplace, t(5) and Johnson SU, intervals reported. Registered after the external review of 2026-10-27, before being run (registration file V1–V4): V1, AMS with AMaLGaM's shift fraction — prediction “no locking, counts within 3 of the half-fraction variant” held except on the far-start Rosenbrock with the Laplace factor (16 vs 29 converged, 30/30 below 1); V2, CMA-ES injection with CSA off and stopping rules off — prediction “0/30, stagnation” failed (30/30 converge); V3, damping of the CSA scale — prediction “convergence restored at d\textsubscript{s}/4 or d\textsubscript{s}/2” held (30/30), while its secondary prediction that all six cells leave the plateau 30/30 failed in one (2d\textsubscript{s}: 0/30, S3); V3b (registered after V3), CSA scale with d\textsubscript{s}/4 on three more factors and the far-start suite — prediction “≥ 25/30 on Sphere and Ellipsoid, ≤ 3 on Rastrigin” held, Rosenbrock (not predicted) 0/30; V4, alignment cos θ — prediction “median ≥ 0.9 in locked runs” held (0.93–0.94), while its secondary prediction “median ≥ 0.7 in the non-locked runs” held for three factors (0.79–0.94) and failed for the half-normal (0.686, S3). Every reported number was re-computed from the raw per-generation data by a separate AI agent (a fresh session of the same AI system, given only the registration text and the raw files; not a human analyst and not an independent research group); the derivation of Section 3 was re-derived by such an agent from its verbal description (this corrected the Gaussian Δ\textsubscript{w} at D = 30 from a Monte-Carlo 1.056 to the closed form 1.058; at the other settings the registered finite-N values were kept, S3) and g\textsubscript{s} reproduced by Monte Carlo (10.70 vs 10.67). Registration files, result reports, raw data (every run, every generation: gap, σ\textsubscript{u}\textsuperscript{2}, σ\textsubscript{⊥}\textsuperscript{2}, scale, distance, eigenvalue ratio), analysis programs and the re-computations are kept by the authors as listed in S2.

\section*{S2. Reproducibility}

All programs are our reference implementation of the algorithm of Section 2.1 plus switches (elitism; step rule AVS / CSA-scale / SDR-AVS; covariance ML / isotropic; elite in or out of the estimate; AMS); with all switches at their defaults the program is bit-identical to the reference implementation. A C99 implementation of the same algorithm (no dependencies beyond the C standard library; every line carries a bilingual comment) covers the Gaussian, half-normal, Laplace, exponential, triangular, Johnson SU, Gamma(k) and Weibull(k) factors and the switches listed above, with AMS at the half fraction and the CSA scale at d\textsubscript{s}; the d\textsubscript{s}/4 damping, AMaLGaM's AMS fraction and the t(5) and Beta factors exist only in the reference implementation. In a shared-stream mode that reads the normal variates of a reference run from a file it reproduces that run's convergence curve to a relative difference below 10\textsuperscript{\ensuremath{-}12} and the elite gap to a few × 10\textsuperscript{\ensuremath{-}10} for the Gaussian, half-normal, Laplace, Gamma(16), exponential and Johnson SU factors and for the AVS and CSA-scale rules; with its own random stream it reproduces the reported results statistically. The CMA-ES of Section 7.1 is our own single-file implementation of the tutorial algorithm [12] (default parameters, no restarts) with an injection switch and a stagnation rule modelled on pycma's tolfun; pycma itself was not used for any reported run. Environment of the reference runs: Python 3.13, numpy 2.5.3, scipy 1.18.1, single-threaded BLAS. The authors' project archive contains, per experiment, the registration file, the runner, the raw JSON per cell, the automatic-verdict script, the result report and the re-computation by a separate AI agent. Neither the archive nor the two implementations are publicly available yet; a public, versioned archive is in preparation, and until it exists the timing of the registrations and the re-computations cannot be checked from the public record.

\emph{Cross-platform sensitivity.} A re-run by a co-author (T. Qian) on a separate Windows 11 workstation (Intel Core Ultra 9 285K; same library versions; the C99 implementation as a MinGW-w64 build of the same sources) of the 84 cells behind Tables 2, 3, 5 and 6 and Sections 6.3 and 7.2 gave the following. With the same random stream (PCG64, seed 3), 13 of the 84 cells reproduce the Linux final values bit for bit; in the other 71 the last-bit differences of the matrix routines are amplified over the 800 generations, so individual runs end differently, but every count of 30 (successes, runs below f = 1, locked runs) differs from the Linux value by at most 3, and every locked-gap median of Tables 2 and 5 agrees to within 0.05 \% (the τ = 0.25 Gamma(64) entry rounds to 8.13 instead of 8.12; the collapse-state gaps of the elite-excluded variant, of order 10\textsuperscript{12}, differ by about 1 \%). Of the 218 printed numbers derived from these cells, 207 are reproduced exactly and 11 differ by 1–3 (Table 3: D = 30 Gamma(16) converged 22 vs 21, Triangular 29 vs 28; D = 50 Triangular left 14 vs 12; τ = 0.25 Gaussian left 20 vs 17 and converged 6 vs 5, Gamma(64) converged 23 vs 22; τ = 0.5 Triangular left 16 vs 14; Table 5: control Gamma(16) converged 22 vs 21, SDR-AVS Gamma(16) converged 22 vs 25; Table 6: far-start rotated Ellipsoid, AVS, Gaussian, runs below 1: 6 vs 3; Section 6.3: Johnson SU D = 30 left 20 vs 23). The 12 locked-run counts of the Table-2 rows included in the re-run (D = 50, τ = 0.25, τ = 0.5), all locked-run counts of Table 5 and all 36 success counts of the original far-start columns of the design-rule check are identical. The C99 implementation, run on the same machine, reproduces the curve, elite gap and mult of the shared-stream check to 10\textsuperscript{\ensuremath{-}12} (curve) and 10\textsuperscript{\ensuremath{-}15} (mult) for all six factor/rule combinations, and its 20 cells agree with the same code on Linux (same xoshiro256∗∗ stream) bit for bit in two cells and within the above tolerances in the rest, except for the number of late escapes on the far-start rotated Ellipsoid (final f < 1 after a locked phase), which ranges from 2 to 6 of 30 runs over the two platforms and the two implementations and is the quantity most sensitive to the random details of the curvature channel. No conclusion of the paper depends on these counts. A later re-run by the same co-author of 12 representative cells with the C99 implementation (the Windows verification package of S8) passed the package's check, which compares summaries, not trajectories: success counts and counts of runs below f = 1 within ±3 (with a wider, pre-set tolerance for the late-escape count on the far-start rotated Ellipsoid) and locked-gap medians within 1 \%. In that run the locked-run counts and the locked-gap medians of all 12 cells equalled the reference values to the printed precision; eight cells matched in every count and four differed by 1–4 in a success or below-1 count.

\section*{S3. Quantities added after the external review}

\emph{Overtaking inside the lock} (Sphere, D = 30, N = 509, seed 3; an improvement event is a generation in which mult rises, i.e. the elite improved; counted over generations 60–150). Runs fall into three classes: strict lock (0 events), lock with isolated overtakings (1–5 events) and ignited (> 5 events, the ≈ 50 \% improvement equilibrium of Section 5.2). Strict / isolated / ignited: Gaussian 29 / 0 / 1; Laplace 18 / 2 / 10; Gamma(64) 25 / 0 / 5; Gamma(16) 10 / 1 / 19; triangular 11 / 0 / 19; t(5) 8 / 21 / 1; Johnson SU 4 / 9 / 17; half-normal and exponential 0 / 0 / 30. Over the locked runs (strict + isolated) the rate of overtaking events per generation is 0.2 \% (Laplace), 1.3 \% (t(5)) and 1.9 \% (Johnson SU), against the tail probability 1 − G(g\textsubscript{s})\textsuperscript{N−1} of the along-u marginal of 0.07 \%, 1.5 \% and 1.6 \%: overtaking in the lock is a tail event of the sampling marginal, and it re-anchors rather than frees the run (t(5): 29 locked runs, 0/30 leave the plateau). At D = 50 and τ = 0.5 the factors of Table 2 and the Johnson SU have at most one run with isolated overtakings (t(5) at D = 50: 5 of 30).

\emph{Two counts of “locked”} (generations 60–150; registered definition mult ≡ 1 / including isolated overtakings): D = 30: Gaussian 29 / 29, Laplace 18 / 20, Gamma(64) 25 / 25, Gamma(16) 10 / 11, triangular 11 / 11, t(5) 8 / 29, Johnson SU 4 / 13; D = 50: Gaussian 30 / 30, Laplace 29 / 29, Gamma(64) 30 / 30, Gamma(16) 26 / 26, triangular 26 / 26, Johnson SU 27 / 28; the Table-5 variants: isotropic 0 / 0 and AMS 0 / 0 for all four factors, elite excluded 30 / 30 (Gaussian, Laplace, Gamma(16)) and 26 / 26 (half-normal), SDR-AVS 29 / 29, 18 / 20, 10 / 11, 0 / 0. The registered counts are kept in the tables.

\emph{Alignment} (V4): median over generations 60–150 of cos θ = û\textsuperscript{T}v between the whitened skew direction û and v = L\textsuperscript{T}u/‖L\textsuperscript{T}u‖, the image of the selection direction u in whitened coordinates: Laplace 0.936 (18 locked runs) / 0.806 (12 others), t(5) 0.937 / 0.935, Gamma(16) 0.929 / 0.785, half-normal — / 0.686 (no locked run; 60 \% of its generations have ι = 0 and no skew direction). Channel quantities at s = 0.89 instead of 0.95 (Monte Carlo, 4000 replicates, a fresh stream): g\textsubscript{s} rises by 5.9 \% (Laplace, 8.67 → 9.18 in this estimate), 4.2 \% (t(5)), 3.6 \% (Gamma(16)) and 7.5 \% (Johnson SU); applied to the Table-1 values: 8.63 → 9.14, 9.13 → 9.51, 9.09 → 9.42, 8.22 → 8.84.

\emph{Maturity statistic under neutral selection} (D = 30, N = 509, M = 178, s = 0.95, the selected set drawn at random, 40 runs × 80 generations after a 40-generation burn-in): E m = 0.995 ± 0.015 (Gaussian), 1.011 ± 0.015 (half-normal), 1.009 ± 0.016 (exponential); the whitening uses the covariance of the same selected set, as in the algorithm. The script of this calibration was not archived separately and the meaning of its ± was not recorded. It was therefore re-computed for v9 with a separately written C99 program: no objective and no elite, the M selected points being a random subset of the N fresh samples; the gate forced open at s = 0.95 along the whitened averaged-shift direction; the same path recursion, ridge and self-whitening as the algorithm; 8000 runs (two samples of 4000) × 80 generations after a 40-generation burn-in. It gives E m = 1.000 ± 0.001 (Gaussian), 0.990 ± 0.001 (half-normal) and 0.982 ± 0.001 (exponential), mean ± standard error over runs (the standard deviation of the run means is 0.05, so that two standard errors over 40 runs are 0.016, matching the ± of the earlier calibration). With the gate forced open, the skewed factors thus lower E m by 1–2 \%, whereas the earlier calibration, whose set-up cannot be reconstructed in detail, gave values 1 \% above 1. Both place E m within about 2 \% of 1 under neutral selection; neither includes the re-inserted elite, which is a non-neutral part of the full algorithm.

\emph{CSA-scale damping} (V3, Gaussian, D = 30; leave plateau / converge, median final value): (c\textsubscript{p}, d\textsubscript{s} factor) = (0.3, 0.25): 30 / 30, 1.4 × 10\textsuperscript{\ensuremath{-}18}; (0.3, 0.5): 30 / 30, 4.0 × 10\textsuperscript{\ensuremath{-}10}; (0.3, 1): 30 / 0, 4.7 × 10\textsuperscript{\ensuremath{-}4}; (0.3, 2): 0 / 0, 1.99; (0.1, 1): 30 / 0, 0.13; (0.6, 1): 30 / 0, 7.3 × 10\textsuperscript{\ensuremath{-}3}. With d\textsubscript{s}/4 the Laplace, Gamma(16) and half-normal factors also converge 30/30 on the D = 30 Sphere (V3b).

\emph{CMA-ES with stopping rules disabled} (V2; elite injected, σ frozen, seeds 201–230, budget 10\textsuperscript{6}): D = 30, 30/30 at a median of 77 389 evaluations (range 76 076–78 312; 5 528 generations); D = 50, 30/30 at 227 632 (223 872–229 049; 15 176 generations). In the registered run the same seeds were stopped by the stagnation rule (no improvement of the best value by more than 10\textsuperscript{\ensuremath{-}12} relative over 10 + ⌈30D/λ⌉ = 75 (D = 30) or 110 (D = 50) generations) after 277–2969 (D = 30, median 524) and 309–1915 (D = 50, median 692) generations with best values 2 × 10\textsuperscript{\ensuremath{-}4} … 32.

\emph{Added in v9: Gaussian channel quantities under the two conventions.} For the Gaussian factor the main text uses the population (N → ∞) moments of the truncated normal at the default setting (Table 1 and every D = 30 prediction) and, at the other settings of Section 4, the finite-N Monte-Carlo estimates of the registered grid (mean and variance of the M largest of N draws, 3000 replicates). The table lists both for all eight settings, with the measured locked gap (registered definition; first random stream) and its deviation from each prediction. The registered grid also contained a finite-N estimate at D = 30 (g\textsubscript{s} = 10.70), which the main text replaced by the population value 10.67 after the re-derivation recorded in S1. No verdict depends on the convention: the two predictions differ by at most 0.5 \% for M ≥ 88, and by 2.1 \% at M = 38, where no run locks.

\begin{table*}[!t]\centering
{\footnotesize \textbf{Table S3.1. Gaussian factor: finite-N Monte-Carlo (MC, the registered grid) and population closed-form (CF) channel quantities, the predictions they give, and the measured locked gap on the Sphere.}\par}\vspace{4pt}
\begin{adjustbox}{max width=\textwidth}
\begin{tabular}{lccccccccccc}\hline
Setting & N / M & MC: Δ\textsubscript{w}, r\textsubscript{w} & MC: F\textsubscript{max} & MC: g\textsubscript{s} & CF: Δ\textsubscript{w}, r\textsubscript{w} & CF: F\textsubscript{max} & CF: g\textsubscript{s} & Locked runs & Measured gap & Dev. from MC & Dev. from CF \\\hline
D = 10 & 111 / 38 & 1.063, 0.280 & +0.14 & 4.25 & 1.058, 0.288 & +0.12 & 4.16 & 0 & — & — & — \\
D = 20 & 285 / 99 & 1.060, 0.285 & +0.90 & 7.76 & 1.058, 0.288 & +0.88 & 7.73 & 26 & 7.50 & −3.3 \% & −3.0 \% \\
D = 30 & 509 / 178 & 1.056, 0.285 & +1.59 & 10.70 & 1.058, 0.288 & +1.56 & 10.67 & 29 & 10.44 & −2.4 \% & −2.1 \% \\
D = 50 & 1077 / 376 & 1.059, 0.287 & +2.78 & 15.85 & 1.058, 0.288 & +2.77 & 15.83 & 30 & 15.57 & −1.8 \% & −1.7 \% \\
τ = 0.25 & 509 / 127 & 1.268, 0.242 & +1.31 & 9.20 & 1.271, 0.242 & +1.31 & 9.20 & 24 & 8.92 & −3.1 \% & −3.1 \% \\
τ = 0.5 & 509 / 254 & 0.797, 0.363 & +1.63 & 12.13 & 0.798, 0.363 & +1.63 & 12.13 & 30 & 11.94 & −1.6 \% & −1.6 \% \\
N/2 & 254 / 88 & 1.060, 0.284 & +0.79 & 7.26 & 1.058, 0.288 & +0.77 & 7.23 & 18 & 6.97 & −4.1 \% & −3.6 \% \\
2N & 1018 / 356 & 1.057, 0.287 & +2.68 & 15.40 & 1.058, 0.288 & +2.66 & 15.39 & 30 & 15.16 & −1.6 \% & −1.5 \% \\
\hline\end{tabular}
\end{adjustbox}
\end{table*}

\emph{Added in v9: gate statistics.} From the archived per-generation medians over the 30 runs of the mechanism study (far-start Sphere, D = 30, seed 3): the median of ι is 1 at every generation from 2 to 256 for the Laplace factor and from 2 to 262 for t(5) — both locked, with 2 \% of the distance covered at generation 100 — that is, until the numerical collapse of Section 5.1. For the half-normal it is 1 through generation 66 (35 \% of the distance covered), 0.77, 0.21 and 0 at generations 70, 90 and 100, and at most 0.006 from generation 93 on (0 except at generation 96; 98 \% of the distance covered at generation 100); for Weibull(1.5) it is 1 through generation 46 and 0 from generation 100 (98.7 \%); for the exponential it is 1 through generation 22 and 0 from generation 63. From the V4 runs, per run and generation (a skew direction exists exactly when ι > 0): in the window 60–150 a skew direction exists in every generation of every locked run (Laplace 18 runs, t(5) 8, Gamma(16) 10); in the non-locked runs it is absent in 0 \% (Laplace, t(5)), 2.1 \% (Gamma(16)) and 59.7 \% (half-normal) of the run-generations. The gate is thus open in locked runs and closes only as an escaping population approaches the optimum; Sections 3.5 and 8 are worded accordingly. (The per-run record shows ι > 0; that ι = 1 is shown by the median over the 30 runs.)

\emph{Added in v9: paired analysis of the matched pairs (Section 6.3).} All factors of a setting were run with the same seed, so run i of two factors starts from the same initial population and uses the same normal variates. Counts of run pairs (both members leave the plateau / only the right-skewed member / only the symmetric member / neither): Laplace and Gamma(10), D = 30: 5 / 25 / 0 / 0; D = 50: 0 / 16 / 0 / 14; t(5) and Gamma(16), D = 30: 0 / 30 / 0 / 0; D = 50: 0 / 4 / 0 / 26; Laplace and Johnson SU, D = 30: 5 / 18 / 0 / 7; D = 50: 0 / 2 / 0 / 28. Exact McNemar tests (binomial test on the discordant pairs): two-sided with Holm correction over the four cells of the first two pairs, 1.8 × 10\textsuperscript{\ensuremath{-}7}, 6.1 × 10\textsuperscript{\ensuremath{-}5}, 7.5 × 10\textsuperscript{\ensuremath{-}9} and 0.125; one-sided for the Johnson SU pair, 3.8 × 10\textsuperscript{\ensuremath{-}6} and 0.25. The registered Fisher tests give 1.6 × 10\textsuperscript{\ensuremath{-}11}, 3.9 × 10\textsuperscript{\ensuremath{-}6}, 6.8 × 10\textsuperscript{\ensuremath{-}17} and 0.11 (two-sided, Holm correction over the four cells) and 3.0 × 10\textsuperscript{\ensuremath{-}6} and 0.25 (one-sided, uncorrected, Johnson SU pair).

\section*{S4. Changes made after the external review (v4.4 → v4.5)}

An external review of v4.4 (64 items) was checked item by item; the checking record is archived with the registration files. Changes to the text: locking described as metastable (abstract, Sections 1, 3.4, 5.1, 10) with the overtaking counts above; Proposition 5 restated with its domain (M ≥ 2, Δ\textsubscript{w} > 0, r\textsubscript{w} > 0; r\textsubscript{w} < a for a fixed point) and the tangent case F\textsubscript{max} = 0; the closure of Section 3.3 named as such (fixed M, not N → ∞); Proposition 3 restricted to weighted sums with a fixed whitening, the maturity statistic calibrated by simulation; the algorithm of Section 2.1 written with time indices and the recording time of the gap diagnostic stated; the SDR trigger and the AMS fraction specified, with AMaLGaM's own fraction added to Table 6; the CMA-ES cell with CSA off re-run without stopping rules and the “fatal” verdict withdrawn (Section 7.1, Table 4); the CSA-scale damping examined and a d\textsubscript{s}/4 column added to Table 6; Section 7.5 re-read accordingly; the half-normal fixed-point statement of Section 4 and the count of fixed-point factors in Section 9 corrected; the N-dependence statements of the abstract, contributions and conclusion corrected to the data of Section 6.2; the null-model comparison restated with one error definition (ratio 2.2, not “three times”); the Fisher tests of Section 6.3 reported as one-sided with Holm correction within each registered family; “at no cost” restricted to the success count; the 42-cell count split into 40 registered cells and 2 later cells (one below the registered minimum of locked runs); the alignment cos θ measured and its effect on g\textsubscript{s} reported; reference [19] completed; the list of failed registered items in Section 9 completed.

\section*{S5. Changes v4.5 → v5}

Prepared for IEEE TEVC (abstract 100–200 words, title without acronyms). Title shortened to “Elite Locking in Maximum-Likelihood Gaussian Estimation-of-Distribution Algorithms”. Abstract rewritten (326 → 195 words) and checked against the text by a separate AI agent; no number changed. Sections 7.5 and 10: “0–2/30 for AVS” now states that it refers to the locking factors (the half-normal factor converges 30/30 under AVS, Table 6). No other change; results, tables and figures are those of v4.5.

\section*{S6. Changes v5 → v6}

A final review of v5 by a separate AI agent (title, abstract, every table against the archived raw data, the mathematics of Section 3 and Appendix A, and all references) found two errors and several imprecisions, all inherited from v4.5; the corrected text is in v6. (1) Section 7.5: the registered prediction P2 concerned the three centred functions the registration called unimodal, f1 Sphere, f2 rotated Ellipsoid and f3 Rosenbrock — not f6 Ackley as v5 stated; the verdicts 9/9 (AMS) and 3/9 (CSA scale) are unchanged, and the remark that the registration called Ackley unimodal is withdrawn (it did not). (2) Section 5.2: the number of escaping runs entering the expansion window on the fresh stream is 2, 7, 8, 21, 18, 30 and 29 (v5 gave 1, 7, 5, 20, 19, 30 and 30, which mixed two streams); the factor medians of G\textsubscript{u} and their ordering are unchanged. (3) Section 4: the registered and computed quantity is the median over locked runs of the time-averaged gap over generations 60–150, not the median of per-run medians; Table 2 was always computed this way; the two Johnson SU cells are restated with the same definition (+2.6 \% and −0.6 \% instead of +1.8 \% and −0.5 \%). (4) Section 2.3: r\textsubscript{w} varies three-fold (0.288–0.897), not four-fold. (5) Section 10: the “no loss on the centred suite” statement now names AMS; the damped CSA scale was not run there. (6) Section 7.3: “AVS fires at generation 3–4” replaced by “mult first reaches 1.5 at generation 3–4” (every variant has a first improvement at generation 1). (7) The “external review” is identified as an independent pre-submission review of v4.4 commissioned by the authors; two wording traces removed from S1 and S2. (8) Last digits: Section 5.2 χ\textsuperscript{2} mean 0.73 (was 0.72); S3 Laplace tail probability 0.07 \% (was 0.08 \%); S3 overtaking statement at D = 50 qualified (t(5): 5 of 30 runs with isolated overtakings); Section 7.3 AMS gap after generation 20 restated as a median over generations 20–100 (0.7–0.8); Table 1 note on the last digit of g\textsubscript{s} for three factors.

\section*{S7. Changes v6 → v7}

(1) Section 5.1: the typical values of g, q and ρ\textsubscript{e} before the first improvement could not be reproduced digit for digit from the archived per-run data, and the definition behind them had not been archived. They are restated with an explicit definition (improvement event as in S3; first improvement at generation 5 or later; early ignition = mult ≥ 1.5 by generation 150; locked runs compared at the same generations) and recomputed: factor medians g = 6.8–8.7, q = 2.4–3.7, ρ\textsubscript{e} = 3.0–4.4 against 0.50–0.67 (v6: g = 6–8, q = 1.8–2.9, ρ\textsubscript{e} = 2.3–5.1 against ≈ 0.8–1.1; the last range is the ρ\textsubscript{e} of all runs at generation 10, not of locked runs). The direction of the statement is unchanged; the Gamma(16) split at generation 10 is reproduced unchanged. (2) Abstract: the eight interventions are “consistent with” rather than “confirm” the mechanism. (3) EDA, EMNA, UMDA\textsubscript{c} and CMA-ES are expanded at first use in the text; Section 2.1 states mult\textsubscript{0} = 1; the Table 1 note gives the parameterisation of the five further factors. (4) Wording: the “external review” is defined at its first occurrence (S1) and called an independent review in Section 1; S3 “such run” made explicit. (5) S2: the account of the two implementations is shortened to what reproducibility needs (shared-stream agreement of the C99 implementation with the reference runs; the late-escape count on the far-start rotated Ellipsoid, the one count outside the tolerances, given as its range 2–6 of 30 over the two platforms and implementations); no result changed. (6) The list of supplementary sections at the end of the main text now includes S5–S7.

\section*{S8. Changes v7 → v8}

A final machine review of v7 (a complete re-computation of every number of Tables 1–6 and of the text from the archived raw per-generation data with independently written C programs, a re-derivation of (2)–(4), a check of the code against Section 2.1, a check of every reference against its publisher record, and a check of the anonymised files) found no error affecting any result or conclusion and three points of presentation, corrected here. (1) Table 1 note: the two sources of the g\textsubscript{s} column were stated the wrong way round; the column is the D = 30 channel-quantity estimate of the settings grid of Section 4 (the values used in Table 2), and it is the Monte-Carlo stream of the threshold study that gives 9.97, 9.10 and 9.91 for Gamma(64), Gamma(16) and the triangular factor. The tabulated values are unchanged. (2) Reference [20]: the year of publication is 2005, not 2006. (3) Typesetting of the anonymised PDFs: the small-capital section headings produced by the XeLaTeX build carried Greek and Cyrillic look-alike glyphs in the text layer (the rendering was correct); the headings are now set with a font that has true small capitals, and the extracted text has been checked. The code, data and Windows verification packages are unchanged from v7 (same contents and SHA-256 inside the archives; only the archive names carry the new version number), so the Windows verification of the v7 package by a co-author (12 cells, all within the tolerances of its check, S2) applies unchanged.

\section*{S9. Changes v8 → v9}

A further pre-submission review of v8 by a second AI system (19 items), requested by the first author, was checked item by item against the raw data and the registration files; the checking record is kept with the project. No number of Tables 1–6 changes (the former Table 6 is now Tables 6 and 7); the p-values of the unnumbered table of Section 6.3 are replaced by the registered ones (item 12). Mathematics: (1) Proposition 5 and the derivation before it are restricted to the branch g > Δ\textsubscript{w} on which the closure is meaningful; the real-valued extension of the map always has a negative fixed point, which is outside the closure, and “the gap decreases every generation” is limited to iterates that remain on the branch; a proof sketch is added. (2) The remark after Proposition 5 no longer states that the full algorithm “cannot lock” without a fixed point or that a locked state “exists” with one: the criterion classifies the fixed points of the closure and gives a conditional prediction of the plateau gap, and is neither necessary nor sufficient for stagnation of the full algorithm (also Sections 1, 9 and 10). Sources and evidence: (3) the Gaussian channel quantities are stated by setting — population closed form at the default setting, registered finite-N Monte-Carlo estimates elsewhere — in Section 2.3, the notes of Tables 1 and 2, Section 9 and the new Table S3.1. (4) Statements that materials “are archived” or “released with the paper” are replaced by their actual status: kept by the authors, not yet public, a public versioned archive in preparation; “registered” is defined as the authors' internal record; the “external review”, the “second analyst”, the “independent” reviews of S5 and S6 and the re-derivation are identified as AI systems or agents, and the cross-platform re-runs as the work of a co-author (Sections 1, 7.1 and 9, the new section on data and code availability, S1, S2, S5, S6, S8; this supersedes the descriptions in S6 (7) and S7 (4)). (5) S1 now states the two secondary predictions of V3 and V4 that were not met. (6) S2 states what the C99 implementation covers and what the Windows verification package checks. Wording and scope: (7) the novelty statement of Section 1.1 is narrowed to the single-elite gap closure, its fixed-point criterion and the test of the predicted gap. (8) The gate statements of Sections 3.5 and 8 are restricted to locked runs and reconciled with S3 (new gate statistics in S3). (9) Proposition 3 is restricted to fresh samples and weights independent of them; the calibration of the implemented statistic is reported as a simulation, re-computed for v9 (S3). (10) Section 5.1: the early-escape and total plateau-leaving counts preserve the broad separation of the factors but not their full ordering. (11) Section 6.2: “weaker truncation” corrected to a smaller selected fraction; the note of Table 3 states that the 2N row has twice the evaluations. (12) Section 6.3: the table reports the registered p-values (two-sided Fisher test with Holm correction; one-sided for the Johnson SU pair); because the members of a pair share the random stream, an exact paired McNemar analysis is added (no verdict changes); the statement that the residual difference in r\textsubscript{w} is “far too small” to matter is withdrawn. (13) Sections 7.3, 7.5 and 10 and the abstract: statements about “every” improvement-triggered rule, about CMA-ES in general, about AMaLGaM itself and about what a curved valley “must” have are limited to the algorithms, functions and budgets tested. (14) Section 1: the intervention corrected after the review is the third of Section 7, not “the eighth”. Presentation: (15) the title carries the abbreviation ELOCK; the abstract is rewritten; reference [21] is now a public preprint. (16) Table 4: the account of the stopped runs is moved to the caption; Table 6 is set with one row per function and factor, and the centred benchmarks form the new Table 7; Table 5's caption names the relaxed lock count correctly. (17) Notation: the whitened skew direction û, the slope direction u and its whitened image v = L\textsuperscript{T}u/‖L\textsuperscript{T}u‖ are distinguished (Sections 2.2, 2.3, 4, S3); the name of the random-number generator xoshiro256∗∗ is typeset correctly in S2. (18) Section 7.3: the Gaussian locked gap under SDR-AVS is given by the registered definition (10.44; the earlier 10.45 was the median of per-run medians) and is identical to that of the AVS control. (19) Further wording: the difference between the M largest of N draws and the conditional M − 1 largest of N − 1 is no longer called O(1/M) (no bound is given); Section 9 notes that factors and variants of a setting share the random stream; Section 4 distinguishes the 4 000 populations of the error study from the 3 000 of the registered grid; the preceding study is identified as an unpublished feasibility study of the authors. New computations for v9, with three C99 programs kept with the project: from the archived raw data, the measured gaps and deviations of Table S3.1, the gate statistics and the paired tests; analytically, the closed-form Gaussian predictions and the negative fixed point of the extended map; by simulation, the neutral-selection calibration of S3. The code, data and Windows verification packages are unchanged.
\end{document}